\documentclass[10pt,twocolumn,letterpaper]{article}

\usepackage[pagenumbers]{cvpr} %
\usepackage{float}
\usepackage{graphicx}
\usepackage{nicematrix}
\usepackage{pifont}
\usepackage{multirow}
\usepackage[table]{xcolor}
\usepackage{cuted}
\usepackage{capt-of}
\usepackage{comment}
\newcommand{\cmark}{\ding{51}}
\newcommand{\xmark}{\ding{55}}

\definecolor{cvprblue}{rgb}{0.21,0.49,0.74}
\usepackage[pagebackref,breaklinks,colorlinks,allcolors=cvprblue]{hyperref}
\usepackage{xurl} %
\usepackage{graphicx}

\newcommand{\methodName}{Counting Agent}

\title{Agentic Text-Guided Object Counting and Detection}

\author{Niki Amini-Naieni\thanks{Work done as a Student Researcher at Google DeepMind.}\\
University of Oxford
\and
Ivana Kaji\'{c}\\
Google DeepMind
}

\begin{document}

\maketitle

\begin{abstract}

Counting and detecting \emph{any} object in images specified by text is important for applications ranging from cell counting in medicine to wildlife monitoring in ecology. Currently, the leading approach to this task is to use specialist open-world counting models, designed and trained explicitly for counting and detection. However, such Specialist Counters lack reasoning capabilities, work best when they are prompted with visual exemplars in addition to text, and are sensitive to their hyperparameter settings. To address these limitations, we propose \methodName, an approach that pairs
a Multi-Modal Large Language Model (MLLM) with a Specialist Counter. The MLLM
guides image enhancement and selects prompts and thresholds for the counter,
verifying each step, and then diagnoses the counter's failure modes and
corrects them by revising these inputs or editing the predicted bounding boxes. Across six counting and detection benchmarks, \methodName\ outperforms its Specialist Counter, and its natural language interface allows users to provide richer information about the counting task than a class name alone.
\end{abstract}    
\section{Introduction}
\label{sec:intro}

Counting and detecting \emph{any} object in images has a wide variety of applications. Medical practitioners count and localize hundreds of cells to diagnose diseases~\cite{lempitsky2010mesa, amininaieni2026countgdplusplus, graham2021conic}, ecologists monitor animal populations to assess the health of ecosystems~\cite{amininaieni2026countvid, arteta2016countinginwild, swanson2015snapshotserengeti}, and materials scientists track the formation and growth of metallic crystals~\cite{liotti2018crystal, amininaieni2026countvid}. A single system that solves all these problems without task-specific training would accelerate discoveries across these fields, but current approaches are not yet general and adaptable enough.
\begin{figure}[t]
  \centering
   \includegraphics[width=\linewidth]{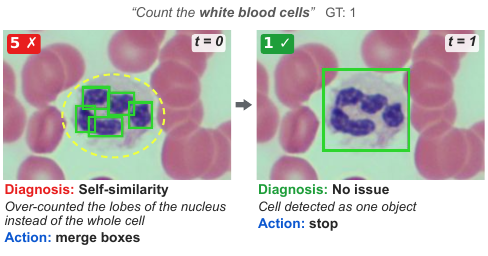}
\caption{\textbf{Illustration of \methodName.} The agent inspects and corrects a Specialist Counter's bounding boxes. At $t{=}0$ it diagnoses \emph{self-similarity} and merges the boxes; at $t{=}1$ it verifies the result and stops. Agent outputs are shortened, and the ground truth is shown for reference only.}
\label{fig:teaser}
\end{figure}

Specialist `open-world' counters come closest to this goal. Given a text description or `visual exemplars' (bounding boxes around example instances), they output boxes for all target objects without re-training~\cite{amininaieni2026countgdplusplus, pelhan2024geco, pelhan2026geco2, nguyen2026countingdetr, pelhan2024dave}. However, their best performance depends on carefully chosen inputs, including positive and negative exemplars, inference hyperparameters such as the confidence threshold~\cite{amininaieni2024countgd, amininaieni2026countgdplusplus, liu2025countse}, and pre-processing such as super-resolution and tiling~\cite{amininaieni2026countgdplusplus}. Setting these `knobs' for each new task is tedious, manual work. By contrast, multi-modal large language models (MLLMs) such as Gemini~\cite{geminiteam2025gemini}, GPT~\cite{openai2025gpt5}, Claude~\cite{anthropic2024claude35}, and Qwen-VL~\cite{qwen2025qwen3vl} reason flexibly about images and natural-language requests and can call other models as tools. Their count estimates are increasingly competitive, but they still struggle to localize every instance, particularly in scenes with more than a few dozen objects~\cite{rong2026unicbench, amininaieni2026countgdplusplus, nguyen2025pairtally}. Inaccurate localization reduces the interpretability and verifiability of the results. Without reliable bounding boxes, users cannot check a count or use it for downstream applications. As we show, bounding boxes also allow an MLLM to inspect and correct a counter's output.

Given the accurate localization of detection-based specialist counters and the flexible reasoning of modern MLLMs, we ask whether a single counting and detection system can benefit from both. Recent work has shown that MLLMs can orchestrate external models as tools within iterative reasoning frameworks~\cite{shen2023hugginggpt, suris2023vipergpt, guo2026agenticvidsumm}. In such general-purpose agents, however, a counting model is one tool among many. It is called once with a class name, and its output is taken at face value. Yet specialist counters fail in characteristic and well-documented ways, such as counting parts of an object instead of the whole, detecting only instances that closely resemble the visual exemplars, or firing on repetitive background textures (\cref{fig:teaser}, \cref{sec:actions}). Their accuracy also depends strongly on the prompts and thresholds chosen for each image. Using a specialist counter well means diagnosing \emph{how} it failed on a given image and choosing the action that corrects that failure.

To address this gap, we propose \methodName, which pairs an MLLM with a Specialist Counter and closes the loop between them.
Specifically, our contributions are:

\begin{enumerate}
    \item \textbf{Diagnosis-driven correction.} We cast text-guided counting and detection as an MLLM \emph{Orchestrator} iteratively diagnosing and correcting a Specialist Counter, acting on both its inputs and outputs, implemented as a stateful graph. Six failure modes, each made observable in a dedicated trace, map to targeted corrective actions.
    \item \textbf{The MLLM as a prompt engineer.} Self-verifying \emph{Image Enhancer} and \emph{Prompt Generator} nodes enhance the image and select positive and negative exemplars and text prompts, and the Orchestrator tunes the confidence threshold, replacing manual per-task tuning.
    \item \textbf{Results and analysis.} \methodName\ outperforms its Specialist Counter on all six benchmarks, achieves the lowest error among text-only methods that output boxes on FSCD-147 (5.85 MAE), and the best detection F1 among all compared methods. Our analysis shows where the gains come from, when the Orchestrator helps or fails, and that MLLMs' direct counts are competitive but degrade when they must localize every instance.
\end{enumerate}

\section{Related Work}
\label{sec:rel_work}

\noindent\textbf{Specialist Counting Models. }Specialist open-world counting models are designed explicitly for counting \emph{any} object in an image. Unlike standard detectors, they are particularly accurate at identifying repetitions in dense, cluttered scenes~\cite{amininaieni2023countx, amininaieni2026countvid}. Early methods specified the target object with up to three visual exemplars and summed a predicted density map to obtain the count~\cite{lu2018cac, djukic2023loca, liu2022countr}. Later work added text descriptions~\cite{mondal2026abacus, amininaieni2023countx, jiang2023clipcount}, combinations of text and exemplars~\cite{amininaieni2024countgd}, and \emph{negative} prompts that specify what should not be counted~\cite{amininaieni2026countgdplusplus, huang2026countex}. Accuracy is highest when both accurate exemplars and text are provided. Another line of work outputs bounding boxes, which reveal the locations and extents of the target objects. Counting-DETR~\cite{nguyen2026countingdetr}, GeCo~\cite{pelhan2024geco}, and GeCo2~\cite{pelhan2026geco2} predict boxes from up to three positive exemplars, while PseCo~\cite{huang2024pseco} and DAVE~\cite{pelhan2024dave} also accept text. Open-vocabulary detectors such as Grounding DINO~\cite{liu2024groundingdino}, OWL-ViT~\cite{minderer2022owlvit}, and T-Rex2~\cite{jiang2024trex2} also localize objects from a prompt, but are not designed for dense scenes with many small, repeated instances. CountGD++~\cite{amininaieni2026countgdplusplus, dumery2026mixcount} accepts positive and negative text and visual exemplars and is among the most accurate box-outputting counters when given both, so we use it as our Specialist Counter. However, selecting these prompts requires careful reasoning about the specific image and counting task.

\noindent\textbf{Generalist Reasoning Models \& Agents. }MLLMs such as Gemini~\cite{geminiteam2025gemini}, GPT~\cite{openai2025gpt5}, Claude~\cite{anthropic2024claude35}, and Qwen-VL~\cite{qwen2025qwen3vl} show strong image understanding and reasoning. LLMs and MLLMs also act as controllers that call vision models via plans or programs~\cite{shen2023hugginggpt, suris2023vipergpt, gupta2023visprog, subramanian2023codevqa, wang2024videoagent}, produce visual artifacts~\cite{hu2024sketchpad}, or self-reflect~\cite{guo2026agenticvidsumm}; agent traces can also be distilled into the model~\cite{shi2025aotd}. At counting, however, MLLMs have historically lagged behind specialist models, especially in dense scenes~\cite{amininaieni2026countgdplusplus, qharabagh2024lvlmcount}. UNICBench~\cite{rong2026unicbench} shows that MLLMs handle basic counting problems well but struggle in more challenging settings, and even Molmo~\cite{deitke2025molmo}, which is explicitly trained for counting, is challenged by scenes with more than 40 objects~\cite{deitke2025molmo, amininaieni2026countgdplusplus}. Several MLLMs can output bounding boxes, and Gemini and Qwen-VL are explicitly trained for grounding~\cite{google_gemini_image_understanding, qwen2025qwen3vl}. However, even when an MLLM's direct count is competitive, its box-level counting and localization lag behind specialist counters (\cref{sec:discussion}). This motivates delegating counting and detection to specialists while using the MLLM for reasoning.

\noindent\textbf{Agentic Counting. }Treating counting as an agentic task has received limited attention. Existing counting systems combine MLLMs with detectors or counters in a single, open-loop pass~\cite{qharabagh2024lvlmcount, chen2026groundcount}, or train MLLMs to reason about counts directly~\cite{yu2025perceptionr1, liu2025visionreasoner}, rather than closing the loop on a specialist's predictions. The general-purpose agents above~\cite{shen2023hugginggpt, gupta2023visprog, suris2023vipergpt, subramanian2023codevqa} can express counting, but invoke the counting tool once and trust its output, without inspecting its predictions, diagnosing its errors, or adjusting its prompts and thresholds; nor are they evaluated on counting benchmarks. Visual Sketchpad~\cite{hu2024sketchpad} and DetToolChain~\cite{wu2024dettoolchain} use visual tools to support MLLM reasoning and detection, but neither uses a specialist counter or corrects its predictions. Closer to our setting, in CountGD++~\cite{amininaieni2026countgdplusplus} an LLM calls the counter as a tool in fixed procedures, but does not tune its parameters or diagnose and correct its predictions. \methodName\ instead (i) closes the loop on a Specialist Counter's predictions, (ii) chooses corrective actions from a counting-specific model of how specialists fail, and (iii) acts on both the inputs and the outputs of the counter.

\section{The \methodName~Framework}
\label{sec:method}

\begin{figure*}[t]
  \centering
   \includegraphics[width=\linewidth]{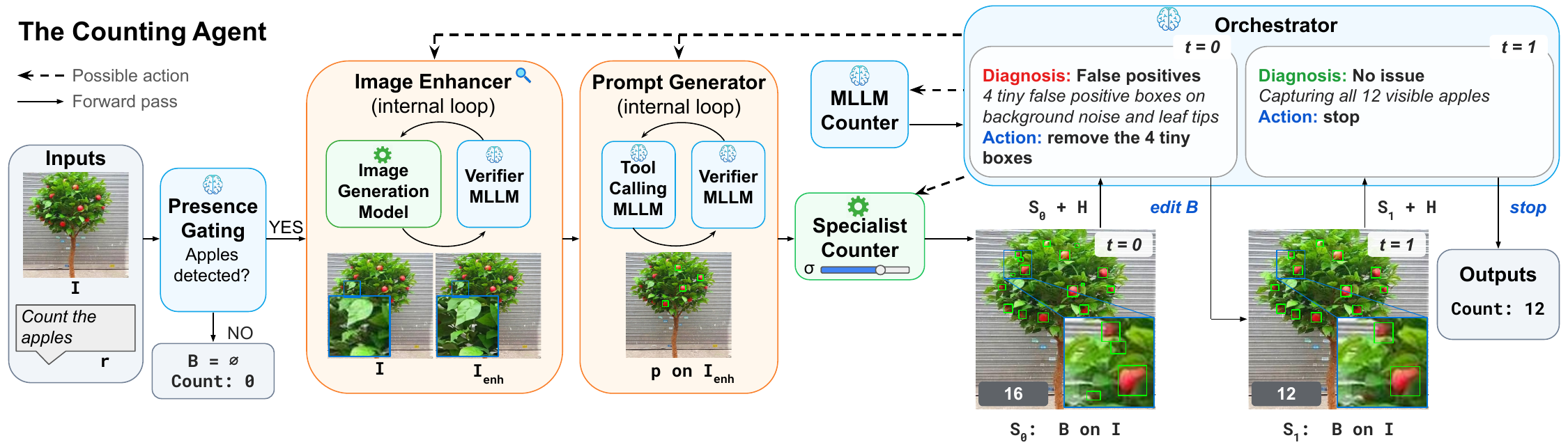}
   \caption{\textbf{\methodName\ framework.} A first pass through the inference graph (Image Enhancer, Prompt Generator, Specialist Counter) produces the state $\mathcal{S}_0$. At each step $t$, the Orchestrator reads the current state $\mathcal{S}_t$ and its action history $\mathcal{H}$, diagnoses issues, and either acts (editing the bounding boxes directly or re-routing through the graph, dashed) or stops. Here, the Image Enhancer generatively upsamples the input (insets in $I$ and $I_{enh}$); at $t{=}0$ the Orchestrator removes four small false positives (insets in $\mathcal{S}_0$ and $\mathcal{S}_1$), and at $t{=}1$ it finds no issue and stops.}
   \label{fig:method}
\end{figure*}

Our objective is text-specified object detection and counting. Given an input image $I$ and a textual request $r$ to count a type of object in $I$, \methodName~outputs a set of bounding boxes $B = \{b_{i}\}$ such that each box encapsulates a single target instance, and $|B|$ is the total count. This formulation is a standard practice in object counting literature ~\cite{amininaieni2023countx, jiang2023clipcount, kang2024vlcounter}.

\methodName~is implemented as the directed graph in \cref{fig:method} with a central MLLM Orchestrator. The graph produces a state containing the bounding boxes as well as intermediate outputs at every time step. The Orchestrator examines this state, diagnoses failure modes, and takes actions to correct them. The actions re-route information through the graph, resulting in a new state and set of bounding boxes. Once the Orchestrator is satisfied with the bounding boxes, the system reaches its final state, and the boxes are enumerated to obtain the count. \cref{sec:graph} and \cref{sec:actions} describe the graph and actions, while \cref{sec:rich_count} shows how the agent allows for specifying properties of the counting \emph{task} in addition to the target object.

\subsection{The Directed Inference Graph}
\label{sec:graph}
The environment is represented as a directed graph $\mathcal{G} = (V, E)$, where each node calls a model (MLLM or image generator) or a tool. By routing the user request through the graph, the \methodName~produces a state $\mathcal{S}=(r, I, I_{enh}, p, B)$, where $r$ is the user request, $I$ is the original image, $I_{enh}$ is the enhanced image, $p$ are the automatically constructed prompts for the Specialist Counter, and $B$ is the current set of bounding boxes. The initial state $\mathcal{S}_{0}$ is obtained by passing the user request and input image through the graph until it reaches the Orchestrator node $O \in V$ for the first time at $t = 0$.

\noindent\textbf{Presence Gating. }An MLLM call first checks whether the target object is present; if not, the agent stops and outputs an empty set of boxes and a count of zero, skipping the rest of the graph.

\noindent\textbf{Image Enhancer. }To help the Specialist Counter separate and detect instances, a promptable image generation model upsamples the image and sharpens the boundaries between instances while preserving their locations and counts. A verifier MLLM checks the result for semantic or geometric drift and, if it finds any, revises the generation prompt. The loop stops when the verifier accepts the image or after a maximum number of iterations. If the limit is reached without acceptance, the original image is used.

\noindent\textbf{Prompt Generator. }Given the enhanced image $I_{enh}$ and the user request $r$, the Prompt Generator constructs the Specialist Counter's prompts $p = (t^{+}, E^{+}, \{t^{-}_{i}\}, \{E^{-}_{i}\})$: positive text, positive visual exemplars, and negative texts with their corresponding exemplars. A tool-calling MLLM selects representative exemplars and concise text prompts in the syntax required by the Specialist Counter. A verifier MLLM inspects the prompts overlaid on the image and checks that positive exemplars cover only target objects and negative exemplars only non-target objects, that each exemplar encloses a single instance, and that together they represent the target across the scene. If not, it revises the tool-calling MLLM's prompt. As in the Image Enhancer, the loop stops when the verifier is satisfied or after a maximum number of iterations. If the limit is reached without acceptance, only the text prompt is passed to the Specialist Counter.

\noindent\textbf{Specialist Counter. }The Specialist Counter is an off-the-shelf multi-modal counting model~\cite{amininaieni2024countgd, amininaieni2026countgdplusplus} that outputs bounding boxes $B$ for every object described by the prompts $p$, with an adjustable confidence threshold $\sigma$. Raising $\sigma$ usually trades recall for precision. We use CountGD++ trained on MixCount~\cite{dumery2026mixcount}, a recent counter that accepts both text and positive and negative exemplar prompts, but it can be replaced by another specialist counter with minimal changes to the pipeline. While often highly accurate, it suffers from systematic errors described in \cref{sec:actions}.

\noindent\textbf{Orchestrator. }The Orchestrator evaluates the current state $\mathcal{S}_{t}$ and its action history $\mathcal{H}$, diagnoses issues, and takes corrective actions (\cref{sec:actions}) until it is satisfied or its action budget is exhausted. The boxes $B_{f}$ of the final state $\mathcal{S}_{f}$ are enumerated to obtain the count.

\noindent\textbf{MLLM Counter. }When the Orchestrator judges that the Specialist Counter has failed catastrophically, it can fall back to the MLLM Counter, an MLLM call that counts the target objects and outputs their bounding boxes. As the Specialist Counter is usually more accurate, it serves only as a fallback.

\subsection{Failure Modes \& Actions}
\label{sec:actions}
This section describes how the Orchestrator evaluates the state, diagnoses failure modes, and takes actions to correct them.

\noindent\textbf{Trace. } The \emph{trace} is a record representing the state in a way such that failures in the counting process are easy to diagnose by the Orchestrator. The trace is composed of the user request, the current set of predicted boxes, the input image, the enhanced image, the visual exemplars plotted onto the enhanced image, and the predicted boxes plotted onto both the original and the enhanced image. The Orchestrator examines this trace to identify systematic failure modes. The elements of the trace are chosen so that the failure modes in \cref{tab:failure_modes} become visually observable. For instance, plotting the predicted boxes on both $I$ and $I_{enh}$ exposes image enhancement errors.

\begin{table}[t]
\centering
\footnotesize
\setlength{\tabcolsep}{4pt}
\renewcommand{\arraystretch}{1.15}
\begin{tabular}{@{}>{\raggedright\arraybackslash}p{0.22\linewidth}
                  >{\raggedright\arraybackslash}p{0.38\linewidth}
                  >{\raggedright\arraybackslash}p{0.32\linewidth}@{}}
\toprule
\textbf{Failure mode} & \textbf{Symptom in the trace} & \textbf{Recommended action} \\
\midrule
Self-similarity      & Several boxes on parts of one object             & Merge boxes, or call MLLM Counter if pervasive \\
Enhancement error    & Boxes correct on $I_{enh}$, misplaced on $I$     & Re-run Image Enhancer with corrective prompt \\
Under-counting       & Clear target instances without boxes             & Lower $\sigma$ or add boxes \\
False positives      & Boxes on noise, background, or unrelated objects & Raise $\sigma$ or remove boxes \\
Sticky exemplars     & Only instances resembling the exemplars detected & Re-run Prompt Generator for diverse exemplars \\
Look-alike objects   & Boxes on similar but non-target objects          & Re-run Prompt Generator with negative exemplars \\
\bottomrule
\end{tabular}
\caption{\textbf{Specialist Counter failure modes and corrective actions.} Failure modes diagnosed by the Orchestrator, the symptom that reveals each in the trace, and the recommended action. The Orchestrator may choose other actions and parameters.}
\label{tab:failure_modes}
\end{table}
\noindent\textbf{Failure Modes. }The Orchestrator is instructed to identify and classify failure modes in the counting process. It is given a set $\mathcal{I}$ of six pre-defined failure modes that are well known in the counting literature~\cite{liu2022countr, amininaieni2023countx, amininaieni2024countgd, nguyen2025pairtally, amininaieni2026countgdplusplus, dumery2026mixcount}, listed in \cref{tab:failure_modes} together with the symptom that reveals each of them in the trace. If the Orchestrator identifies any failure mode in $\mathcal{I}$, it decides on a corrective action to take.

\noindent\textbf{Actions. }The Orchestrator may choose an action from a set of pre-defined actions $\mathcal{A}$: (1) editing the bounding boxes itself, (2) calling the MLLM Counter with a specific counting prompt, (3) calling the Image Enhancer with a new prompt, (4) adjusting the confidence threshold $\sigma$ of the Specialist Counter, and (5) calling the Prompt Generator with additional instructions on how to select the visual exemplars. For each failure mode, the Orchestrator is given recommended actions (\cref{tab:failure_modes}). For example, small self-similarity errors can be fixed by merging boxes, whereas pervasive ones warrant calling the MLLM Counter. These recommendations are advisory: it is up to the Orchestrator to judge which action to take and with which parameters.

\noindent\textbf{Action History. }The action history $\mathcal{H}$ allows the Orchestrator to assess how well its previous actions affected the counting process and how much work it has done so far to inform its next steps and when to stop. $\mathcal{H}$ includes detected failure modes, the action taken together with the parameters of the action (\eg, confidence threshold and prompts), and the resulting count at each iteration. Given the trace and the action history, the Orchestrator either selects the next action or decides that the bounding boxes are accurate enough and stops.

\subsection{Detailed Counting Requests}
\label{sec:rich_count}
Specialist counters accept only short class names~\cite{amininaieni2023countx, amininaieni2024countgd, amininaieni2026countgdplusplus} or attribute phrases~\cite{dai2024referring}, so users cannot describe the counting \emph{task} itself, for example that `the penguins look like tiny black rocks and move in herds,' or that cars hidden under trees should be counted. Because the agent receives the request through an MLLM, such task-level details are taken into account without any change to the framework. The Prompt Generator translates the request into the Specialist Counter's prompts, and the Orchestrator uses it when judging and correcting the counter's predictions. \cref{fig:carpk} shows an example on CARPK~\cite{hsieh2017drone}, where the request asks to include cars hidden under trees or cut off at the image border, and the Orchestrator adds hidden cars that the Specialist Counter missed.

\section{Experiments}
\label{sec:experiments}
\methodName\ is applied to all six datasets given only a text request, with dataset-specific differences noted in \cref{sec:implementation}. Cost, latency, and action statistics are in the appendix.
\subsection{Datasets \& Metrics}
\noindent\textbf{Datasets. }The agent is evaluated on the FSCD-147~\cite{ranjan2021famnet, nguyen2026countingdetr} test set (1190 images covering 29 different classes and 7-3701 objects per image), Blood Cell Detection~\cite{aslan2024blood} (100 microscopic images of 11-33 red and white blood cells per image), the Fruits  test set of OmniCount-191~\cite{mondal2025omnicount} (303 images with up to 8 different fruits in each image and at most 3 instances per fruit), the BuckTales~\cite{bucktales} dataset (51 aerial images of numerous wild antelopes), the CARPK~\cite{hsieh2017drone} test set (459 aerial drone images of cars with 2-188 cars per image), and PairTally~\cite{nguyen2025pairtally} (681 images, each containing two visually similar object categories). These datasets were selected to cover a wide range of use cases, from standard counting benchmarks to application-oriented real-world images.

\noindent\textbf{Metrics. }To evaluate counting accuracy, the Mean Absolute Error (MAE) and Root Mean Squared Error (RMSE) from \cite{liu2022countr, amininaieni2024countgd, amininaieni2026countgdplusplus, ranjan2021famnet, pelhan2024geco, pelhan2026geco2} are used. To evaluate detection accuracy, we report precision (Prec), recall (Rec), and F1 at an IoU threshold of 0.5, matching predicted and ground-truth boxes by highest IoU. These metrics do not depend on confidence scores, which are no longer meaningful once \methodName\ edits, adds, and removes the Specialist Counter's boxes.

\subsection{Implementation}
\label{sec:implementation}
The graph in \cref{fig:method} is implemented with Gemini 3.5 Flash~\cite{gemini35flash2026} as the MLLM, Nano Banana Pro Image~\cite{gemini3proimage2025} as the Image Generation Model, and CountGD++ trained on MixCount~\cite{amininaieni2026countgdplusplus, dumery2026mixcount}, denoted CountGD++\textsubscript{MixCount}, as the Specialist Counter. CountGD++\textsubscript{MixCount} is used as it achieves SoTA counting performance on FSCD-147 and PairTally when all available positive and negative visual exemplar and text prompts are provided. Gemini 3.5 Flash is used for its low latency and cost, since the agent issues multiple MLLM calls per image. The Image Enhancer and Prompt Generator loops run for at most 5 iterations each, and the Orchestrator for at most 100 actions. In practice, it intervenes on 42\% of queries, with 1.4 actions on average when it does. On CARPK, BuckTales, and OmniCount, the Image Enhancer was not enabled. Results on these datasets are therefore obtained with the remaining components only. In text-only settings, the CountGD++ baselines follow the protocol of~\cite{amininaieni2026countgdplusplus} and supply their own visual exemplars (they reuse their most confident boxes from a first pass as exemplars for a second pass and, on FSCD-147, also add exemplars cropped from generated images of the object). \methodName\ uses only the exemplars from its Prompt Generator. Unless stated otherwise, the agent receives only the request ``Count $\{class\_name\}$.'', where $\{class\_name\}$ is taken from FSC-147-D~\cite{amininaieni2023countx} for FSCD-147, is the cell type (``the red blood cells'' or ``the white blood cells'') for Blood Cell Detection, the fruit name (\eg ``the sugar apples'') for OmniCount, and the dataset's class name otherwise (\eg ``the wild antelopes'').

\begin{figure}[t]
  \centering
   \includegraphics[width=\linewidth]{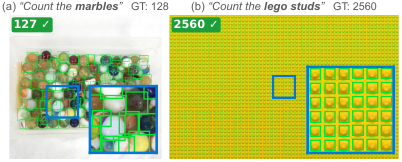}
   \caption{\textbf{Final predictions on FSCD-147.} \methodName\ predictions in green. Insets enlarge the blue regions.\protect\footnotemark[1]}
   \label{fig:fsc147_qual}
\end{figure}

\begin{table}[t]
\begin{center}
{\fontsize{8}{10}\selectfont\setlength{\tabcolsep}{4pt}\begin{NiceTabular}{l|c|c|c|c|c} 
\hline
     & \multicolumn{5}{c}{FSCD-147 Test Text Only}\\
   Method & \multicolumn{2}{c}{Counting} & \multicolumn{3}{c}{Detection}\\
   & MAE $\downarrow$ & RMSE $\downarrow$ & Prec $\uparrow$ & Rec $\uparrow$ & F1 $\uparrow$\\
   \hline
   \multicolumn{6}{l}{\textit{Count only}}\\
   \rowcolor{gray!20} $\text{DAVE}_{prm}$~\cite{pelhan2024dave} & 14.90 & 103.42 & - & - & -\\
   \rowcolor{gray!20} CAD-GD~\cite{wang2025cadgd} &  10.35 & 86.88 & - & - & -\\
   \rowcolor{gray!20} GroundingREC~\cite{dai2024referring} &  10.12 & 107.19 & - & - & -\\
   \rowcolor{gray!20} Gemini 3.5~\cite{gemini35flash2026} & 9.96 & 100.72 & - & - & -\\
   \rowcolor{gray!20} CountSE~\cite{liu2025countse} &  7.84 & 82.99 & - & - & -\\
   \rowcolor{gray!20} ABACUS~\cite{mondal2026abacus} & \textbf{5.03} & \textbf{27.03} & - & - & -\\
    \multicolumn{6}{l}{\textit{Count \& detect}}\\
    Gemini 3.5~\cite{gemini35flash2026} & 25.96 & 142.23 &  89.77 & 56.85 & 69.61 \\
   CountGD++~\cite{amininaieni2026countgdplusplus} & 8.39 & 27.03 & 75.72 & 82.30 & 78.87\\
   CountGD++\textsubscript{MixCount}~\cite{dumery2026mixcount} & 12.05 & 110.50 & 78.67 & 80.41 & 79.53\\
   \textbf{Ours} & \textbf{5.85} & \textbf{18.99} & 79.81 & 82.21 & \textbf{80.99}\\

\hline
\end{NiceTabular}}
\vspace{-1mm}
\caption{\label{tab:fscd147} Results on {\bf FSCD-147}~\cite{ranjan2021famnet, nguyen2026countingdetr} for image counting methods given only text input. Bold marks the best MAE, RMSE, and F1 within each group (count only [gray rows]; count \& detect [white rows]).}
\end{center}
\end{table}
\footnotetext[1]{In qualitative figures, count chips compare the prediction with the ground truth: \cmark\ (green) within 1\%, $\approx$ (amber) within $\max(1, 5\%)$, and \xmark\ (red) otherwise.}

\subsection{Results}

\noindent\textbf{FSCD-147~\cite{nguyen2026countingdetr, ranjan2021famnet}. }\cref{tab:fscd147} and \cref{fig:fsc147_qual} report text-only results. The agent achieves the best counting accuracy among text-based methods that output boxes, outperforming both its Specialist Counter (CountGD++\textsubscript{MixCount}) and its MLLM (Gemini 3.5). ABACUS, which outputs only a count, has a lower MAE (5.03) but a higher RMSE (27.03 vs.\ 18.99) and provides no localization. The agent achieves high recall while maintaining high precision, giving the best F1, and beats its Specialist Counter on all metrics. For the methods we ran (\methodName\ and Gemini 3.5), we corrected 4 of the 1{,}190 prompts (``the legos'' to ``the lego studs''), following prior work that corrects erroneous FSC-147 prompts~\cite{amininaieni2023countx, amininaieni2024countgd, liu2025countse}. With the original prompts, the agent obtains 6.68 MAE and 26.60 RMSE, still the best among count \& detect methods and the lowest RMSE overall. In contrast, the correction does not help the two specialists we evaluated, CountGD++ (8.39 to 8.61 MAE) and CountGD++\textsubscript{MixCount} (12.05 to 12.08), suggesting that the agent makes better use of the more precise description.

\noindent\textbf{Blood Cell Detection~\cite{aslan2024blood}. }Given only the brief text request, the agent outperforms specialists that receive both the text prompt \textit{and} a visual exemplar annotated in each image (\cref{tab:blood_cell_detection_and_omnicount}a). Thanks to its negative prompts and box edits, \methodName\ reduces the MAE of its Specialist Counter from 11.44 to 0.88 and raises F1 from 59.62 to 90.03, achieving the best counting and detection accuracy.

\begin{figure}[t]
  \centering
   \includegraphics[width=\linewidth]{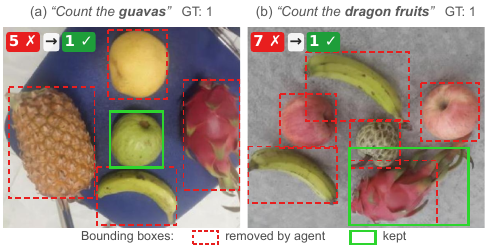}
   \caption{\textbf{Correcting the Specialist Counter on OmniCount (Fruits)~\cite{mondal2025omnicount}.} At $t{=}0$, the Specialist Counter boxes look-alike fruits: five boxes for one guava (a), seven for one dragon fruit (b). At $t{=}1$, \methodName\ removes false positives and duplicates (dashed red) and keeps one of its boxes (green).}
   \label{fig:omni}
\end{figure}

\noindent\textbf{OmniCount (Fruits)~\cite{mondal2025omnicount}. }The same holds on OmniCount (\cref{tab:blood_cell_detection_and_omnicount}b, \cref{fig:omni}), where the agent reduces its Specialist Counter's MAE from 1.19 to 0.03 and raises F1 from 65.65 to 96.37, mostly by removing duplicate boxes on look-alike fruits.

\begin{table*}
\begin{center}
{\fontsize{8}{10}\selectfont\begin{NiceTabular}{l|l|l|l|l|l|l|c|c|c|c|c|c|c|c} 
\hline

     & \multicolumn{2}{c}{} & \multicolumn{5}{c}{(a) Blood Cell Detection Test} & \multicolumn{5}{c}{(b) OmniCount (Fruits) Test}\\
    
   Method & \multicolumn{2}{c}{Prompt} & \multicolumn{2}{c}{Counting} & \multicolumn{3}{c}{Detection} & \multicolumn{2}{c}{Counting} & \multicolumn{3}{c}{Detection}\\
   &  $t^{+}$ & $E^{+}$ & MAE $\downarrow$ & RMSE $\downarrow$ & Prec $\uparrow$ & Rec $\uparrow$ & F1 & MAE $\downarrow$ & RMSE $\downarrow$ & Prec $\uparrow$ & Rec $\uparrow$ & F1 $\uparrow$\\
   \hline
  \multicolumn{15}{l}{\textit{Count only}}\\
  \rowcolor{gray!20} CountSE~\cite{liu2025countse} & \cmark & \xmark & 11.17 & 14.34 & - & - & - & 1.78 & 4.41 & - & - & -\\
  \rowcolor{gray!20} Gemini 3.5~\cite{gemini35flash2026} & \cmark & \xmark & \textbf{1.10} & \textbf{2.09} & - & - & - & \textbf{0.019} & \textbf{0.137} & - & - & -\\
  \multicolumn{15}{l}{\textit{Count \& detect}}\\
  Gemini 3.5~\cite{gemini35flash2026} & \cmark & \xmark & 1.93 & 3.60 & 97.26 & 81.87 & 88.90 & \textbf{0.012} & \textbf{0.111} & 95.31 & 95.24 & 95.27\\
  GeCo2~\cite{pelhan2026geco2} & \xmark & \cmark & 9.66 & 11.56 & 50.76 & 68.59 & 58.34 & 2.46 & 2.76 & 31.39 & 97.76 & 47.52\\
  CountGD++~\cite{amininaieni2026countgdplusplus} & \cmark & \cmark & 11.34 & 15.42 & 43.05 & 81.71 & 56.39 & 2.41 & 2.92 & 32.57 & 99.79 & 49.11\\
  CountGD++\textsubscript{MixCount}~\cite{dumery2026mixcount} & \cmark & \cmark & 11.44 & 14.71 & 47.03 & 81.41 & 59.62 & 1.19 & 1.75 & 49.11 & 98.95 & 65.65\\
  \textbf{Ours} & \cmark & \xmark & \textbf{0.88} & \textbf{1.58} & 88.65 & 91.45 & \textbf{90.03} & 0.03 & 0.17 & 96.95 & 95.80 & \textbf{96.37}\\
   \hline

\end{NiceTabular}}
\vspace{-2mm}
\caption{\label{tab:blood_cell_detection_and_omnicount}Results on the (a) {\bf Blood Cell Detection}~\cite{aslan2024blood} and (b) {\bf OmniCount (Fruits)}~\cite{mondal2025omnicount} test sets given positive prompts only. Methods that do not output boxes are grayed out. The symbols for provided prompts are: positive text ($t^{+}$) and 1 positive visual exemplar from inside each image ($E^{+}$).\vspace{-6mm}}
\end{center}
 
\end{table*}

\noindent\textbf{BuckTales~\cite{bucktales}. }The agent significantly outperforms the specialists at both counting and detection (\cref{tab:bucktales}; Fig.~S3 in the appendix). The antelopes are tiny and hard to identify. The MLLM nonetheless picks suitable visual prompts, perhaps recognizing the antelopes by their shadows and silhouettes. Repeating dark holes in the background, which the specialists sometimes detect due to their bias toward repetitions, are successfully removed by the agent.

\begin{table}
\begin{center}
{\fontsize{8}{10}\selectfont\setlength{\tabcolsep}{4pt}\begin{NiceTabular}{l|c|c|c|c|c} 
\hline
     & \multicolumn{5}{c}{BuckTales Test Text Only}\\
   Method & \multicolumn{2}{c}{Counting} & \multicolumn{3}{c}{Detection}\\
   & MAE $\downarrow$ & RMSE $\downarrow$ & Prec $\uparrow$ & Rec $\uparrow$ & F1 $\uparrow$\\
   \hline
    \multicolumn{6}{l}{\textit{Count only}}\\
    \rowcolor{gray!20} CountSE~\cite{liu2025countse} & 27.53 & 42.96 & - & - & -\\
    \rowcolor{gray!20} Gemini 3.5~\cite{gemini35flash2026} & \textbf{6.49} & \textbf{9.88} & - & - & -\\
    \multicolumn{6}{l}{\textit{Count \& detect}}\\
    Gemini 3.5~\cite{gemini35flash2026} & 16.04 & 22.85 & 26.42 & 19.60 & 22.51\\
   CountGD++~\cite{amininaieni2026countgdplusplus} & 37.71 & 52.74 & 4.78 & 1.98 & 2.80 \\
   CountGD++\textsubscript{MixCount}~\cite{dumery2026mixcount} & 33.04 & 48.91 & 12.53 & 5.79 & 7.92\\
   \textbf{Ours} & \textbf{9.04} & \textbf{12.68} & 25.57 & 23.73 & \textbf{24.62}\\

\hline
\end{NiceTabular}}
\vspace{-1mm}
\caption{\label{tab:bucktales} Results on {\bf BuckTales}~\cite{bucktales} for image counting methods given only text input. Methods that do not output boxes are grayed out.}
\end{center}
 
\end{table}

\begin{figure}[t]
  \centering
   \includegraphics[width=\linewidth]{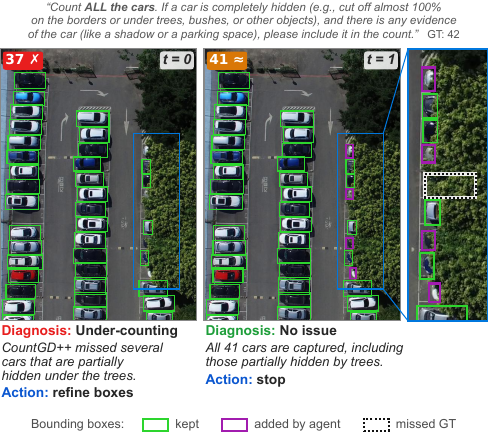}
   \caption{\textbf{Correcting the Specialist Counter on CARPK.} At $t{=}1$, the Orchestrator keeps the $t{=}0$ boxes (green) and adds cars hidden under the trees (purple), raising the count from 37 to 41 (ground truth 42). Right: zoom on the tree line; the dotted box is a canopy-covered car that is still missed.}
   \label{fig:carpk}
\end{figure}

\noindent\textbf{CARPK~\cite{hsieh2017drone}. }Here the agent receives the detailed request at the top of \cref{fig:carpk}, which describes the counting \emph{task} as well as the target object, whereas the specialists can only accept the class name ``car.'' The agent leverages this information to improve its Specialist Counter's predictions and achieves the lowest counting error among the compared methods (\cref{tab:carpk}). It also localizes the cars accurately, reaching 96.61 F1 at IoU 0.5 (97.47 precision, 95.77 recall).

\begin{table}
\begin{center}
{\fontsize{8}{10}\selectfont\begin{NiceTabular}{l|c|c}
   \hline
   & \multicolumn{2}{c}{CARPK Test Text Only}\\
   Method & MAE $\downarrow$ & RMSE $\downarrow$\\
   \hline
   \multicolumn{3}{l}{\textit{Count only}}\\
   \rowcolor{gray!20} CLIP-Count~\cite{jiang2023clipcount} & 11.96 & 16.61\\
   \rowcolor{gray!20} ABACUS~\cite{mondal2026abacus} & 8.41 & 10.84\\
   \rowcolor{gray!20} CounTX~\cite{amininaieni2023countx} & 8.13 & 10.87\\
   \rowcolor{gray!20} VLCounter~\cite{kang2024vlcounter} & 6.46 & 8.68\\
   \rowcolor{gray!20} Gemini 3.5~\cite{gemini35flash2026} & 3.05 & 4.99\\
   \rowcolor{gray!20} CountSE~\cite{liu2025countse} & \textbf{2.79} & \textbf{4.20}\\
   \multicolumn{3}{l}{\textit{Count \& detect}}\\
   Gemini 3.5~\cite{gemini35flash2026} & 3.75 & 5.55\\
   CountGD++~\cite{amininaieni2026countgdplusplus} & 2.48 & 3.74\\
   CountGD++\textsubscript{MixCount}~\cite{dumery2026mixcount} & 2.39 & 3.48\\
   \textbf{Ours} & \textbf{2.16} & \textbf{3.19}\\
   \hline
   \end{NiceTabular}}
   \vspace{-2mm}
   \caption{\label{tab:carpk} Counting results on the {\bf CARPK}~\cite{hsieh2017drone} car counting dataset for image counting methods given only text input. Results for the other methods use the class name ``car''. \methodName\ and the MLLM baseline receive the full request shown in \cref{fig:carpk}. Methods that do not output boxes are grayed out.\vspace{-6mm}}
\end{center}
\end{table}

\begin{figure}[t]
  \centering
   \includegraphics[width=\linewidth]{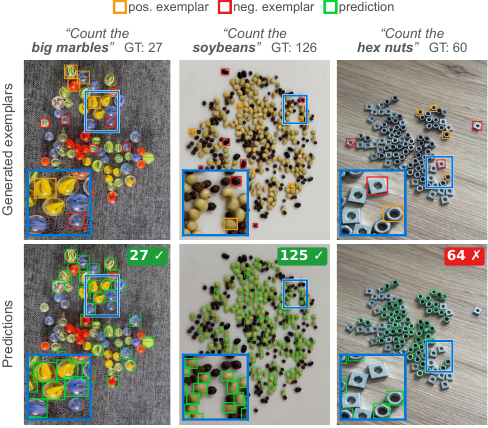}
   \caption{\textbf{Generated exemplars and final predictions on PairTally~\cite{nguyen2025pairtally}.} Top: positive (orange) and negative (red) exemplars selected by the Prompt Generator from the text request alone. Bottom: resulting predictions (green). Insets enlarge the blue regions.}
   \label{fig:pairtally}
\end{figure}

\noindent\textbf{PairTally~\cite{nguyen2025pairtally}. }As on Blood Cell Detection, the agent given only text outperforms its specialist counters given visual exemplars and text (\cref{tab:pairtally}). The Prompt Generator selects positive and negative visual and textual prompts for the Specialist Counter (top row of \cref{fig:pairtally}). PairTally's ground-truth counts contain errors that have since been corrected. \cref{tab:pairtally} reports on the original ground truth, and on the corrected one the agent obtains 26.95 / 52.62 MAE / RMSE.

\begin{table}
\begin{center}
{\fontsize{8}{10}\selectfont\begin{NiceTabular}{l|c|c|c|c}
   \hline
   & \multicolumn{2}{c}{} & \multicolumn{2}{c}{PairTally Test}\\
   Method & \multicolumn{2}{c}{Prompt} & \multirow{2}{*}{MAE $\downarrow$} & \multirow{2}{*}{RMSE $\downarrow$}\\
   & $t^{+}$ & $E^{+}$ & &\\
   \hline
   \multicolumn{5}{l}{\textit{Count only}}\\
   \rowcolor{gray!20} Qwen2.5-VL~\cite{nguyen2025pairtally} & \cmark & \xmark & 59.36 & -\\
   \rowcolor{gray!20} LLaMA-3.2~\cite{nguyen2025pairtally}  & \cmark & \xmark & 54.67 & -\\
   \rowcolor{gray!20} Gemini 3.5~\cite{gemini35flash2026} & \cmark & \xmark & \textbf{29.66} & \textbf{54.63}\\
   \multicolumn{5}{l}{\textit{Count \& detect}}\\
   Gemini 3.5~\cite{gemini35flash2026} & \cmark & \xmark & 42.72 & 76.29\\
   GeCo2~\cite{pelhan2026geco2} & \xmark & \cmark & 52.36 & 76.46\\
   GeCo~\cite{pelhan2024geco} & \xmark & \cmark & 50.24 & 73.41\\
   DAVE~\cite{pelhan2024dave} & \xmark & \cmark & 47.37 & 84.31\\
   CountGD++~\cite{amininaieni2026countgdplusplus} & \cmark & \cmark & 46.41 & 69.52\\
   CountGD++\textsubscript{MixCount}~\cite{dumery2026mixcount} & \cmark & \cmark & 43.36 & 67.02\\
   HieraCount~\cite{liu2026hieracount} & \cmark & \cmark & 36.27 & 65.76\\
   \textbf{Ours} & \cmark & \xmark & \textbf{30.04} & \textbf{55.91}\\
   \hline
   \end{NiceTabular}}
   \vspace{-2mm}
   \caption{\label{tab:pairtally} Counting with positive prompts on {\bf PairTally}~\cite{nguyen2025pairtally} (original ground truth; corrected-GT results are in the text). Methods that do not output boxes are grayed out. Prompts: positive text ($t^{+}$) and 3 manually annotated positive exemplars ($E^{+}$); - : RMSE not reported. PairTally has no box annotations.\vspace{-6mm}}
\end{center}
\end{table}

\subsection{Ablations and Analysis}
\label{sec:ablations}
\begin{table}[t]
\begin{center}
{\fontsize{8}{10}\selectfont\setlength{\tabcolsep}{3pt}\begin{NiceTabular}{cccc|rr|rr}
\hline
\multicolumn{4}{c|}{Components} & \multicolumn{4}{c}{FSCD-147 Test}\\
Gating & Enh. & Prompt & Orch. & MAE $\downarrow$ & $\Delta$ & RMSE $\downarrow$ & $\Delta$\\
\hline
\cmark & \xmark & \xmark & \xmark & 13.81 & & 134.29 & \\
\cmark & \cmark & \xmark & \xmark & 13.78 & {\color{gray}$-$0.03} & 133.98 & {\color{gray}$-$0.31}\\
\cmark & \cmark & \cmark & \xmark & 6.92 & {\color{gray}$-$6.86} & 20.26 & {\color{gray}$-$113.72}\\
\cmark & \cmark & \cmark & \cmark & \textbf{5.85} & {\color{gray}$-$1.07} & \textbf{18.99} & {\color{gray}$-$1.27}\\
\hline
\end{NiceTabular}}
\vspace{-1mm}
\caption{\label{tab:ablation_components} \textbf{Component ablation} on {\bf FSCD-147}, adding the nodes of \cref{fig:method} one at a time, starting from the Specialist Counter with text only. $\Delta$: change from the previous row. Enh.: Image Enhancer; Prompt: Prompt Generator; Orch.: Orchestrator, including its MLLM Counter tool; the last row is the full \methodName.}
\end{center}
\end{table}

\noindent\textbf{Components. }\cref{tab:ablation_components} adds the nodes of the graph one at a time on FSCD-147. The first row runs the Specialist Counter from the text alone, without the self-generated exemplars used for its result in \cref{tab:fscd147}; in our graph, exemplars are supplied by the Prompt Generator instead. The Image Enhancer barely changes the error on FSCD-147 ($-$0.03 MAE), but we found it consistently helps on PairTally, where many images are blurry. Removing it increases the agent's MAE by 1.41 (1.54 on the corrected ground truth), though the agent remains well below the Specialist Counter (\cref{tab:pairtally}). The Prompt Generator gives the largest gain ($-$6.86 MAE, $-$113.72 RMSE), and its exemplars also outperform the Specialist's own exemplar strategy (6.92 vs.\ 12.05 MAE). The Orchestrator further reduces the error ($-$1.07 MAE, $-$1.27 RMSE).

\noindent\textbf{Agent behavior. }Across the six benchmarks, the Orchestrator accepts its initial prediction ($t{=}0$) for 58\% of queries and intervenes on the remaining 42\%, which have a 2.5$\times$ higher initial error. It needs 1.6 iterations on average (see the appendix for per-action and per-dataset statistics). Its relative gain is largest on low-count images (\eg, $-$46\% MAE below 20 objects on FSCD-147), and even on PairTally it lowers the error by 14--47\% below 100 objects (Tab.~S4). Its losses concentrate on the highest-count PairTally images, where it falls back to the MLLM Counter more often. The MLLM Counter is invoked on 4.5\% of FSCD-147 images, where it reduces the error on these hard cases, and on 19\% of PairTally images, where it slightly increases the error. Because it must output bounding boxes, it inherits the weakness of box-based MLLM counts, which undercount dense scenes far more than direct counts (42.72 vs.\ 29.66 MAE for Gemini 3.5 on PairTally).

\section{Discussion}
\label{sec:discussion}
\noindent\textbf{Where the gains come from. }In our ablations (\cref{tab:ablation_components}), the generalist MLLM contributes most by choosing what to show the Specialist Counter. The Prompt Generator accounts for most of the improvement, while the Orchestrator adds a smaller, targeted gain by recognizing and intervening on queries with high initial error. The Specialist Counter, in turn, provides the localization. On FSCD-147 its boxes recover far more objects than the MLLM's own boxes (80.41 vs.\ 56.85 recall, \cref{tab:fscd147}), and the agent keeps this advantage while correcting the count (82.21 recall, 80.99 F1).

\noindent\textbf{Language as the interface. }CARPK is the only benchmark on which we evaluated detailed requests, since its partially hidden cars make task-specific instructions, such as whether to include cars under trees, directly relevant. There, the request shapes how the agent corrects the Specialist Counter. Following the instruction to include partially hidden cars, the Orchestrator adds cars under the trees that the Specialist missed (\cref{fig:carpk}). Specialist counters accept only a class name or exemplars, so such task-specific knowledge is otherwise lost.

\noindent\textbf{Standalone MLLM counting. }Tabs.~\ref{tab:fscd147}--\ref{tab:pairtally} also report the agent's MLLM (Gemini 3.5 Flash) used on its own, both as a counter (scalar output) and as a detector (bounding boxes). As a counter it is on par with or better than the agent on BuckTales (6.49 vs.\ 9.04 MAE) and PairTally (29.66 vs.\ 30.04), but the MLLM's own counts vary considerably between runs. Re-running it on BuckTales changed its per-image predictions by 7.3 on average. These gains disappear when it must localize the objects. Counting its own boxes raises its error by up to 2.6$\times$ (FSCD-147 and BuckTales), and its boxes recover far fewer objects, as noted above, increasingly so in dense scenes (Tab.~S1 in the appendix), consistent with prior findings for other MLLMs~\cite{rong2026unicbench, amininaieni2026countgdplusplus, nguyen2025pairtally}. This gap matters for verifying and interpreting the counts. Finally, the more recent Gemini 3.8 Flash~\cite{gemini38flash2026} lowers the scalar error on FSCD-147 (8.37 vs.\ 9.96 MAE; Fig.~S1 in the appendix) but remains far from the agent (5.85). Even as MLLMs improve, pairing their reasoning with a specialist counter thus remains the more accurate and verifiable route to counting and detection, and newer MLLMs can directly replace the agent's MLLM.

\noindent\textbf{Limitations and future work. }Our post-hoc analyses revealed areas of improvement for individual components of the agent, some of which surfaced only on particular datasets. The Presence Gating node is reliable on Blood Cell Detection, where it correctly stops on all images without the target. On FSCD-147, PairTally, and OmniCount it stops on 1--2\% of queries with a non-zero ground truth, but most of these cases (at least 24 of 43; Tab.~S2 in the appendix) stem from ambiguous or inconsistent labels, \eg clear-lens glasses labelled as sunglasses or the same fruit labelled as guava and pear, suggesting that MLLMs could also help flag ambiguous annotations for more reliable evaluation. The Orchestrator's choice of final state also leaves headroom. An oracle that returns the best state visited in hindsight would lower the MAE from 5.85 to 4.61 on FSCD-147 and from 30.04 to 22.33 on PairTally (Tab.~S3 in the appendix). Checking counts against an independent estimate, such as the MLLM's direct count, and learning when to stop are therefore natural next steps. Finally, the most challenging dataset was BuckTales, whose 5472$\times$3078 images contain antelopes only about 38 pixels wide. The downscaled input to the Specialist Counter misses many small animals, and repeating ground holes act as distractors. This highlights an avenue for future work in improving image-based prompting with domain-specific semantics (\eg recognizing animals by their shadows or species-specific features), alongside tiling large images to identify small objects.
\section{Conclusion}
\label{sec:conclusion}
We introduced \methodName, an approach that pairs a generalist MLLM with a Specialist Counter for text-guided object counting and detection. The MLLM prepares the counter's inputs, diagnoses its failures, and corrects its predictions, while the counter supplies the accurate localization that makes counts verifiable and interpretable. Without any task-specific training, the agent outperforms its Specialist Counter on all six benchmarks and achieves the best detection F1 among all compared methods, with most of the gain in our ablations coming from the MLLM's per-image selection of visual exemplars for the counter. Because the MLLM interprets the user's request, the framework accepts richer instructions than a class name alone, and its modular design makes it straightforward to adopt newer MLLMs, richer visual prompts, or additional counters as tools.

\section*{Acknowledgments}
The authors thank Andrew Zisserman and Ross Goroshin for helpful discussions and feedback on the manuscript.

\section*{LLM Usage Statement}
LLMs are a core component of \methodName\ (Gemini 3.5 Flash and Nano Banana Pro Image) and are evaluated as baselines (\cref{sec:experiments}). The method's code, most of the text, and the figures were created by the authors. An LLM-based assistant was used under the authors' direction to refine text and figures, run baseline evaluations and analyses, check citations, and give feedback on the manuscript. The authors reviewed all content and take full responsibility for it.

{
    \small
    \bibliographystyle{ieeenat_fullname}
    \bibliography{main}

\begin{thebibliography}{58}
\providecommand{\natexlab}[1]{#1}
\providecommand{\url}[1]{\texttt{#1}}
\expandafter\ifx\csname urlstyle\endcsname\relax
  \providecommand{\doi}[1]{doi: #1}\else
  \providecommand{\doi}{doi: \begingroup \urlstyle{rm}\Url}\fi

\bibitem[Amini-Naieni and
  Zisserman(2026{\natexlab{a}})]{amininaieni2026countgdplusplus}
Niki Amini-Naieni and Andrew Zisserman.
\newblock {CountGD++: Generalized Prompting for Open-World Counting}.
\newblock In \emph{CVPR}, 2026{\natexlab{a}}.

\bibitem[Amini-Naieni and
  Zisserman(2026{\natexlab{b}})]{amininaieni2026countvid}
Niki Amini-Naieni and Andrew Zisserman.
\newblock {Open-World Object Counting in Videos}.
\newblock In \emph{AAAI}, 2026{\natexlab{b}}.

\bibitem[Amini-Naieni et~al.(2023)Amini-Naieni, Amini-Naieni, Han, and
  Zisserman]{amininaieni2023countx}
Niki Amini-Naieni, Kiana Amini-Naieni, Tengda Han, and Andrew Zisserman.
\newblock {Open-World Text-Specified Object Counting}.
\newblock In \emph{BMVC}, 2023.

\bibitem[Amini-Naieni et~al.(2024)Amini-Naieni, Han, and
  Zisserman]{amininaieni2024countgd}
Niki Amini-Naieni, Tengda Han, and Andrew Zisserman.
\newblock {CountGD: Multi-Modal Open-World Counting}.
\newblock In \emph{NeurIPS}, 2024.

\bibitem[{Anthropic}(2024)]{anthropic2024claude35}
{Anthropic}.
\newblock Claude 3.5 {Sonnet} model card addendum.
\newblock
  \url{https://www-cdn.anthropic.com/fed9cc193a14b84131812372d8d5857f8f304c52/Model_Card_Claude_3_Addendum.pdf},
  2024.

\bibitem[Arteta et~al.(2016)Arteta, Lempitsky, and
  Zisserman]{arteta2016countinginwild}
Carlos Arteta, Victor~S. Lempitsky, and Andrew Zisserman.
\newblock Counting in the wild.
\newblock In \emph{ECCV}, 2016.

\bibitem[Aslan(2020)]{aslan2024blood}
Abd{\"u}ssamet Aslan.
\newblock Blood cell detection dataset.
\newblock Kaggle Dataset, 2020.
\newblock
  \url{https://www.kaggle.com/datasets/draaslan/blood-cell-detection-dataset}.

\bibitem[Bai et~al.(2025)Bai, Cai, Chen, Chen, Chen, Cheng, Deng, Ding, Gao,
  Ge, et~al.]{qwen2025qwen3vl}
Shuai Bai, Yuxuan Cai, Ruizhe Chen, Keqin Chen, Xionghui Chen, Zesen Cheng,
  Lianghao Deng, Wei Ding, Chang Gao, Chunjiang Ge, et~al.
\newblock {Qwen3-VL Technical Report}.
\newblock \emph{arXiv preprint arXiv:2511.21631}, 2025.

\bibitem[Chen et~al.(2026)Chen, Shao, Garg, Karri, and
  Shafique]{chen2026groundcount}
Boyuan Chen, Minghao Shao, Siddharth Garg, Ramesh Karri, and Muhammad Shafique.
\newblock {GroundCount}: Grounding vision-language models with object detection
  for mitigating counting hallucinations.
\newblock \emph{arXiv preprint arXiv:2603.10978}, 2026.

\bibitem[Dai et~al.(2024)Dai, Liu, and Cheung]{dai2024referring}
Siyang Dai, Jun Liu, and Ngai-Man Cheung.
\newblock {Referring Expression Counting}.
\newblock In \emph{CVPR}, 2024.

\bibitem[Deitke et~al.(2025)Deitke, Clark, Lee, et~al.]{deitke2025molmo}
Matt Deitke, Christopher Clark, Sangho Lee, et~al.
\newblock {Molmo and PixMo: Open Weights and Open Data for State-of-the-Art
  Vision-Language Models}.
\newblock In \emph{Proceedings of the IEEE/CVF Conference on Computer Vision
  and Pattern Recognition (CVPR)}, 2025.

\bibitem[{\rlap{\phantom{Dj}}\fontencoding{T1}\selectfont\DJ}uki{\'c}
  et~al.(2023){\rlap{\phantom{Dj}}\fontencoding{T1}\selectfont\DJ}uki{\'c},
  Luke{\v{z}}i{\v{c}}, Zavrtanik, and Kristan]{djukic2023loca}
Nikola {\rlap{\phantom{Dj}}\fontencoding{T1}\selectfont\DJ}uki{\'c}, Alan
  Luke{\v{z}}i{\v{c}}, Vitjan Zavrtanik, and Matej Kristan.
\newblock {A Low-Shot Object Counting Network With Iterative Prototype
  Adaptation}.
\newblock In \emph{ICCV}, 2023.

\bibitem[Dumery et~al.(2026)Dumery, Amini-Naieni, Naini, and
  Fua]{dumery2026mixcount}
Corentin Dumery, Niki Amini-Naieni, Shervin Naini, and Pascal Fua.
\newblock {The MixCount Dataset: Bridging the Data Gap for Open-Vocabulary
  Object Counting}.
\newblock \emph{arXiv preprint arXiv:2605.18063}, 2026.

\bibitem[{Gemini Team, Google}(2025)]{geminiteam2025gemini}
{Gemini Team, Google}.
\newblock {Gemini 2.5: Pushing the Frontier with Advanced Reasoning,
  Multimodality, Long Context, and Next Generation Agentic Capabilities}.
\newblock \emph{arXiv preprint arXiv:2507.06261}, 2025.

\bibitem[{Google}(2026)]{google_gemini_image_understanding}
{Google}.
\newblock {Image Understanding --- Gemini API Documentation}.
\newblock \url{https://ai.google.dev/gemini-api/docs/image-understanding},
  2026.
\newblock Accessed: October 13, 2026.

\bibitem[{Google DeepMind}(2025)]{gemini3proimage2025}
{Google DeepMind}.
\newblock Gemini 3 pro image (``nano banana pro'') model card.
\newblock \url{https://deepmind.google/models/model-cards/gemini-3-pro-image/},
  2025.
\newblock Model ID: gemini-3-pro-image. Accessed: October 10, 2026.

\bibitem[{Google DeepMind}(2026{\natexlab{a}})]{gemini35flash2026}
{Google DeepMind}.
\newblock Gemini 3.5 flash model card.
\newblock \url{https://deepmind.google/models/model-cards/gemini-3-5-flash/},
  2026{\natexlab{a}}.
\newblock Model ID: gemini-3.5-flash. Accessed: November 3, 2026.

\bibitem[{Google DeepMind}(2026{\natexlab{b}})]{gemini38flash2026}
{Google DeepMind}.
\newblock Gemini 3.8 flash model card.
\newblock \url{https://deepmind.google/models/model-cards/gemini-3-8-flash/},
  2026{\natexlab{b}}.
\newblock Model ID: gemini-3.8-flash. Accessed: November 15, 2026.

\bibitem[Graham et~al.(2021)Graham, Jahanifar, Vu, Hadjigeorghiou, Leech,
  Snead, Raza, Minhas, and Rajpoot]{graham2021conic}
Simon Graham, Mostafa Jahanifar, Quoc~Dang Vu, Giorgos Hadjigeorghiou, Thomas
  Leech, David R.~J. Snead, Shan E~Ahmed Raza, Fayyaz~A. Minhas, and Nasir~M.
  Rajpoot.
\newblock {CoNIC: Colon Nuclei Identification and Counting Challenge 2022}.
\newblock \emph{arXiv preprint arXiv:2111.14485}, 2021.

\bibitem[Guo et~al.(2026)Guo, Dou, Li, Men, and Jiang]{guo2026agenticvidsumm}
Miaotian Guo, Shuguang Dou, Yin Li, Aidong Men, and Dongsheng Jiang.
\newblock {Agentic Video Summarization via Self-Reflecting Multimodal
  Understanding}.
\newblock In \emph{CVPR}, 2026.

\bibitem[Gupta and Kembhavi(2023)]{gupta2023visprog}
Tanmay Gupta and Aniruddha Kembhavi.
\newblock {Visual Programming: Compositional Visual Reasoning Without
  Training}.
\newblock In \emph{CVPR}, 2023.

\bibitem[Hsieh et~al.(2017)Hsieh, Lin, and Hsu]{hsieh2017drone}
Meng-Ru Hsieh, Yen-Liang Lin, and Winston~H. Hsu.
\newblock {Drone-based Object Counting by Spatially Regularized Regional
  Proposal Networks}.
\newblock In \emph{ICCV}, 2017.

\bibitem[Hu et~al.(2024)Hu, Shi, Fu, Roth, Ostendorf, Zettlemoyer, Smith, and
  Krishna]{hu2024sketchpad}
Yushi Hu, Weijia Shi, Xingyu Fu, Dan Roth, Mari Ostendorf, Luke Zettlemoyer,
  Noah~A Smith, and Ranjay Krishna.
\newblock {Visual Sketchpad: Sketching as a Visual Chain of Thought for
  Multimodal Language Models}.
\newblock In \emph{NeurIPS}, 2024.

\bibitem[Huang et~al.(2026)Huang, Nguyen, and Hoai]{huang2026countex}
Yifeng Huang, Gia~Khanh Nguyen, and Minh Hoai.
\newblock {CountEx: Fine-Grained Counting via Exemplars and Exclusion}.
\newblock In \emph{ECCV}, 2026.

\bibitem[Huang et~al.(2024)Huang, Dai, Zhang, Zhang, and Shan]{huang2024pseco}
Zhizhong Huang, Mingliang Dai, Yi Zhang, Junping Zhang, and Hongming Shan.
\newblock {Point, Segment and Count: A Generalized Framework for Object
  Counting}.
\newblock In \emph{CVPR}, 2024.

\bibitem[Jiang et~al.(2024)Jiang, Li, Zeng, Ren, Liu, and
  Zhang]{jiang2024trex2}
Qing Jiang, Feng Li, Zhaoyang Zeng, Tianhe Ren, Shilong Liu, and Lei Zhang.
\newblock {T-Rex2}: Towards generic object detection via text-visual prompt
  synergy.
\newblock In \emph{ECCV}, 2024.

\bibitem[Jiang et~al.(2023)Jiang, Liu, and Chen]{jiang2023clipcount}
Ruixiang Jiang, Lingbo Liu, and Changwen Chen.
\newblock {CLIP-Count: Towards Text-Guided Zero-Shot Object Counting}.
\newblock In \emph{ACM MM}, 2023.

\bibitem[Kang et~al.(2024)Kang, Moon, Kim, and Heo]{kang2024vlcounter}
Seunggu Kang, Wonjun Moon, Euiyeon Kim, and Jae-Pil Heo.
\newblock {VLCounter: Text-Aware Visual Representation for Zero-Shot Object
  Counting}.
\newblock In \emph{AAAI}, 2024.

\bibitem[Lempitsky and Zisserman(2010)]{lempitsky2010mesa}
Victor Lempitsky and Andrew Zisserman.
\newblock {Learning to Count Objects in Images}.
\newblock In \emph{NeurIPS}, 2010.

\bibitem[Liotti et~al.(2018)Liotti, Arteta, Zisserman, Lui, Lempitsky, and
  Grant]{liotti2018crystal}
Enzo Liotti, Carlos Arteta, Andrew Zisserman, Andrew Lui, Victor Lempitsky, and
  Patrick~S. Grant.
\newblock {Crystal nucleation in metallic alloys using x-ray radiography and
  machine learning}.
\newblock In \emph{{Science Advances}}, 2018.

\bibitem[Liu et~al.(2022)Liu, Zhong, Zisserman, and Xie]{liu2022countr}
Chang Liu, Yujie Zhong, Andrew Zisserman, and Weidi Xie.
\newblock {CounTR: Transformer-based Generalised Visual Counting}.
\newblock In \emph{BMVC}, 2022.

\bibitem[Liu et~al.(2026{\natexlab{a}})Liu, Wu, and Xie]{liu2026hieracount}
Chang Liu, Haoning Wu, and Weidi Xie.
\newblock Count anything at any granularity.
\newblock \emph{arXiv preprint arXiv:2605.10887}, 2026{\natexlab{a}}.

\bibitem[Liu et~al.(2024)Liu, Zeng, Ren, Li, Zhang, Yang, Jiang, Li, Yang, Su,
  Zhu, and Zhang]{liu2024groundingdino}
Shilong Liu, Zhaoyang Zeng, Tianhe Ren, Feng Li, Hao Zhang, Jie Yang, Qing
  Jiang, Chunyuan Li, Jianwei Yang, Hang Su, Jun Zhu, and Lei Zhang.
\newblock Grounding {DINO}: Marrying {DINO} with grounded pre-training for
  open-set object detection.
\newblock In \emph{ECCV}, 2024.

\bibitem[Liu et~al.(2025)Liu, Zhang, Zhang, and Ke]{liu2025countse}
Shuai Liu, Peng Zhang, Shiwei Zhang, and Wei Ke.
\newblock {CountSE: Soft Exemplar Open-set Object Counting}.
\newblock In \emph{ICCV}, 2025.

\bibitem[Liu et~al.(2026{\natexlab{b}})Liu, Qu, Zhong, Peng, Liu, Yu, and
  Jia]{liu2025visionreasoner}
Yuqi Liu, Tianyuan Qu, Zhisheng Zhong, Bohao Peng, Shu Liu, Bei Yu, and Jiaya
  Jia.
\newblock {VisionReasoner}: Unified reasoning-integrated visual perception via
  reinforcement learning.
\newblock In \emph{ICLR}, 2026{\natexlab{b}}.

\bibitem[Lu et~al.(2018)Lu, Xie, and Zisserman]{lu2018cac}
Erika Lu, Weidi Xie, and Andrew Zisserman.
\newblock {Class-Agnostic Counting}.
\newblock In \emph{ACCV}, 2018.

\bibitem[Minderer et~al.(2022)Minderer, Gritsenko, Stone, Neumann, Weissenborn,
  Dosovitskiy, Mahendran, Arnab, Dehghani, Shen, Wang, Zhai, Kipf, and
  Houlsby]{minderer2022owlvit}
Matthias Minderer, Alexey Gritsenko, Austin Stone, Maxim Neumann, Dirk
  Weissenborn, Alexey Dosovitskiy, Aravindh Mahendran, Anurag Arnab, Mostafa
  Dehghani, Zhuoran Shen, Xiao Wang, Xiaohua Zhai, Thomas Kipf, and Neil
  Houlsby.
\newblock Simple open-vocabulary object detection with vision transformers.
\newblock In \emph{ECCV}, 2022.

\bibitem[Mondal et~al.(2025)Mondal, Nag, Zhu, and Dutta]{mondal2025omnicount}
Anindya Mondal, Sauradip Nag, Xiatian Zhu, and Anjan Dutta.
\newblock {Omnicount}: Multi-label object counting with semantic-geometric
  priors.
\newblock In \emph{AAAI}, 2025.

\bibitem[Mondal et~al.(2026)Mondal, Nag, and Dutta]{mondal2026abacus}
Anindya Mondal, Sauradip Nag, and Anjan Dutta.
\newblock {ABACUS: Adapting Unified Foundation Model for Bridging Image Count
  Understanding and Generation}.
\newblock In \emph{ACM TOG}, 2026.

\bibitem[Naik et~al.(2024)Naik, Yang, Das, Crofoot, Rathore, and
  Sridhar]{bucktales}
Hemal Naik, Junran Yang, Dipin Das, Margaret Crofoot, Akanksha Rathore, and
  Vivek~Hari Sridhar.
\newblock {BuckTales: A Multi-UAV Dataset for Multi-Object Tracking and
  Re-Identification of Wild Antelopes}.
\newblock In \emph{NeurIPS Datasets and Benchmarks Track}, 2024.

\bibitem[Nguyen et~al.(2025)Nguyen, Huang, and Hoai]{nguyen2025pairtally}
Gia~Khanh Nguyen, Yifeng Huang, and Minh Hoai.
\newblock {Can Current AI Models Count What We Mean, Not What They See? A
  Benchmark and Systematic Evaluation}.
\newblock In \emph{Digital Image Computing: Techniques and Applications
  (DICTA)}, 2025.

\bibitem[Nguyen et~al.(2022)Nguyen, Pham, Nguyen, and
  Hoai]{nguyen2026countingdetr}
Thanh Nguyen, Chau Pham, Khoi Nguyen, and Minh Hoai.
\newblock {Few-shot Object Counting and Detection}.
\newblock In \emph{ECCV}, 2022.

\bibitem[{OpenAI}(2025)]{openai2025gpt5}
{OpenAI}.
\newblock {GPT-5 System Card}.
\newblock Technical report, OpenAI, 2025.

\bibitem[Pelhan et~al.(2024{\natexlab{a}})Pelhan, Luke{\v{z}}i{\v{c}},
  Zavrtanik, and Kristan]{pelhan2024dave}
Jer Pelhan, Alan Luke{\v{z}}i{\v{c}}, Vitjan Zavrtanik, and Matej Kristan.
\newblock {DAVE -- A Detect-and-Verify Paradigm for Low-Shot Counting}.
\newblock In \emph{CVPR}, 2024{\natexlab{a}}.

\bibitem[Pelhan et~al.(2024{\natexlab{b}})Pelhan, Luke{\v{z}}i{\v{c}},
  Zavrtanik, and Kristan]{pelhan2024geco}
Jer Pelhan, Alan Luke{\v{z}}i{\v{c}}, Vitjan Zavrtanik, and Matej Kristan.
\newblock {A Novel Unified Architecture for Low-Shot Counting by Detection and
  Segmentation}.
\newblock In \emph{NeurIPS}, 2024{\natexlab{b}}.

\bibitem[Pelhan et~al.(2026)Pelhan, Luke{\v{z}}i{\v{c}}, and
  Kristan]{pelhan2026geco2}
Jer Pelhan, Alan Luke{\v{z}}i{\v{c}}, and Matej Kristan.
\newblock {Generalized-Scale Object Counting with Gradual Query Aggregation}.
\newblock In \emph{AAAI}, 2026.

\bibitem[Qharabagh et~al.(2026)Qharabagh, Ghofrani, and
  Fountoulakis]{qharabagh2024lvlmcount}
Muhammad~Fetrat Qharabagh, Mohammadreza Ghofrani, and Kimon Fountoulakis.
\newblock {LVLM-COUNT}: Enhancing the counting ability of large vision-language
  models.
\newblock \emph{TMLR}, 2026.

\bibitem[Ranjan et~al.(2021)Ranjan, Sharma, Nguyen, and Hoai]{ranjan2021famnet}
Viresh Ranjan, Udbhav Sharma, Thu Nguyen, and Minh Hoai.
\newblock {Learning To Count Everything}.
\newblock In \emph{CVPR}, 2021.

\bibitem[Rong et~al.(2026)Rong, Han, Zhao, Fan, Wan, Guo, Yuan, and
  Gao]{rong2026unicbench}
Chenggang Rong, Tao Han, Zhiyuan Zhao, Yaowu Fan, Jia Wan, Song Guo, Yuan Yuan,
  and Junyu Gao.
\newblock {UNICBench: UNIfied Counting Benchmark for MLLM}.
\newblock In \emph{CVPR}, 2026.

\bibitem[Shen et~al.(2023)Shen, Song, Tan, Li, Lu, and
  Zhuang]{shen2023hugginggpt}
Yongliang Shen, Kaitao Song, Xu Tan, Dongsheng Li, Weiming Lu, and Yueting
  Zhuang.
\newblock {HuggingGPT: Solving AI Tasks with ChatGPT and its Friends in Hugging
  Face}.
\newblock In \emph{NeurIPS}, 2023.

\bibitem[Shi et~al.(2025)Shi, Di, Chen, and Xie]{shi2025aotd}
Yudi Shi, Shangzhe Di, Qirui Chen, and Weidi Xie.
\newblock {Enhancing Video-LLM Reasoning via Agent-of-Thoughts Distillation}.
\newblock In \emph{CVPR}, 2025.

\bibitem[Subramanian et~al.(2023)Subramanian, Narasimhan, Khangaonkar, Yang,
  Nagrani, Schmid, Zeng, Darrell, and Klein]{subramanian2023codevqa}
Sanjay Subramanian, Medhini Narasimhan, Kushal Khangaonkar, Kevin Yang, Arsha
  Nagrani, Cordelia Schmid, Andy Zeng, Trevor Darrell, and Dan Klein.
\newblock {Modular Visual Question Answering via Code Generation}.
\newblock In \emph{Proceedings of the 61st Annual Meeting of the Association
  for Computational Linguistics (Volume 2: Short Papers)}, 2023.

\bibitem[Sur\'is et~al.(2023)Sur\'is, Menon, and Vondrick]{suris2023vipergpt}
D\'idac Sur\'is, Sachit Menon, and Carl Vondrick.
\newblock {ViperGPT: Visual Inference via Python Execution for Reasoning}.
\newblock In \emph{ICCV}, 2023.

\bibitem[Swanson et~al.(2015)Swanson, Kosmala, Lintott, Simpson, Smith, and
  Packer]{swanson2015snapshotserengeti}
Alexandra Swanson, Margaret Kosmala, Chris Lintott, Robert Simpson, Arfon
  Smith, and Craig Packer.
\newblock {Snapshot Serengeti, high-frequency annotated camera trap images of
  40 mammalian species in an African savanna}.
\newblock In \emph{Nature Scientific Data}, 2015.

\bibitem[Wang et~al.(2024)Wang, Zhang, Zohar, and
  Yeung-Levy]{wang2024videoagent}
Xiaohan Wang, Yuhui Zhang, Orr Zohar, and Serena Yeung-Levy.
\newblock {VideoAgent: Long-form Video Understanding with Large Language Model
  as Agent}.
\newblock In \emph{ECCV}, 2024.

\bibitem[Wang et~al.(2025)Wang, Pan, Peng, Cheng, Xiao, Jiang, and
  Cao]{wang2025cadgd}
Zhicheng Wang, Zhiyu Pan, Zhan Peng, Jian Cheng, Liwen Xiao, Wei Jiang, and
  Zhiguo Cao.
\newblock {Exploring Contextual Attribute Density in Referring Expression
  Counting}.
\newblock In \emph{CVPR}, 2025.

\bibitem[Wu et~al.(2024)Wu, Wang, Tang, Wu, He, Ouyang, Torr, and
  Wu]{wu2024dettoolchain}
Yixuan Wu, Yizhou Wang, Shixiang Tang, Wenhao Wu, Tong He, Wanli Ouyang, Philip
  Torr, and Jian Wu.
\newblock {DetToolChain}: A new prompting paradigm to unleash detection ability
  of {MLLM}.
\newblock In \emph{ECCV}, 2024.

\bibitem[Yu et~al.(2025)Yu, Lin, Zhao, Yin, Wei, Peng, Wei, Sun, Han, Ge,
  Zhang, Jiang, Wang, and Tao]{yu2025perceptionr1}
En Yu, Kangheng Lin, Liang Zhao, Jisheng Yin, Yana Wei, Yuang Peng, Haoran Wei,
  Jianjian Sun, Chunrui Han, Zheng Ge, Xiangyu Zhang, Daxin Jiang, Jingyu Wang,
  and Wenbing Tao.
\newblock {Perception-R1}: Pioneering perception policy with reinforcement
  learning.
\newblock In \emph{NeurIPS}, 2025.

\end{thebibliography}
}

\appendix
\clearpage

\maketitlesupplementary

\setcounter{table}{0}\renewcommand{\thetable}{S\arabic{table}}

\setcounter{figure}{0}\renewcommand{\thefigure}{S\arabic{figure}}

\section{Further Experiments \& Analysis}

\subsection{FSCD-147 Prompt Correction}

In four FSCD-147 test images the annotated objects are lego studs, but the FSC-147-D prompt is ``the legos''. We change it to ``the lego studs'', extending CountGD's correction of one such image~\cite{amininaieni2024countgd}. \cref{tab:fscd147} reports \methodName\ and Gemini 3.5 with the corrected prompts. The results copied from prior work use each paper's own prompts. With the original prompts, \methodName\ obtains 6.68 MAE and 26.60 RMSE (5.85 and 18.99 with the corrected prompts). CountGD++ does not benefit from the correction (8.39/27.03 MAE/RMSE with its original prompts, 8.61/27.01 with the corrected ones), nor does CountGD++\textsubscript{MixCount} (12.05/110.50 MAE/RMSE with its original prompts, 12.08/110.51 with the corrected ones), so reporting them with their original prompts does not disadvantage them.

\subsection{Detection Recall vs.\ Object Density on FSCD-147}

\begin{table}[h]\begin{center}
{\fontsize{8}{10}\selectfont\setlength{\tabcolsep}{3.5pt}
\begin{tabular}{l|c|cc|cc}
\hline
Objects/image & Images & \multicolumn{2}{c}{Gemini 3.5 (boxes)} & \multicolumn{2}{c}{\methodName} \\
 & & Recall & Count ratio & Recall & Count ratio \\
\hline
$<50$ & 735 & 87.4 & 0.90 & \textbf{91.5} & 1.00 \\
50--100 & 265 & 68.3 & 0.71 & \textbf{87.4} & 1.01 \\
100--200 & 135 & 51.9 & 0.57 & \textbf{86.5} & 0.99 \\
$\geq 200$ & 55 & 27.0 & 0.36 & \textbf{67.2} & 1.03 \\
\hline
\end{tabular}}
\caption{\label{tab:fscd_density}\textbf{Detection recall vs.\ object density on FSCD-147.} Recall at IoU 0.5 and count ratio (predicted / ground-truth count, summed over images) per ground-truth count bin. Gemini 3.5's boxes miss an increasing fraction of objects as density grows, while \methodName\ maintains substantially higher recall and an unbiased count ratio.}
\end{center}\end{table}

In \cref{tab:fscd_density}, the recall and normalized counting accuracy between \methodName\ and Gemini 3.5 Flash are compared. Gemini 3.5's counting and detection accuracy becomes worse as the images contain more target objects. On the other hand, the boxes from \methodName\ are consistently accurate.

\subsection{Predicted vs.\ Ground-Truth Counts on FSCD-147}

\begin{figure*}[t]
  \centering
  \includegraphics[width=0.52\textwidth]{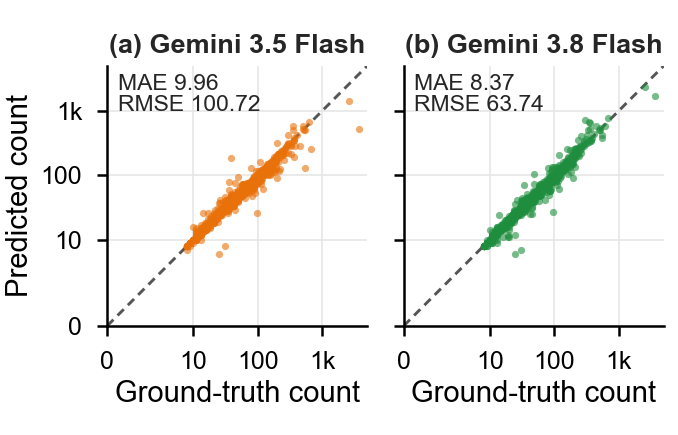}\\[2mm]
  \includegraphics[width=0.96\textwidth]{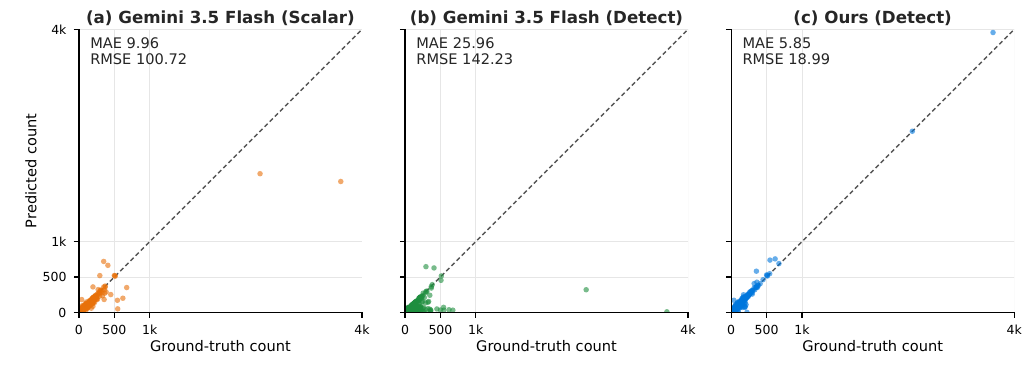}
  \caption{\textbf{Predicted vs.\ ground-truth counts on FSCD-147.} Each dot is one of the 1{,}190 test images, and the dashed line is $y{=}x$. \textbf{Top:} Count-only (scalar) predictions of Gemini 3.5 Flash~\cite{gemini35flash2026} (a) vs.\ Gemini 3.8 Flash~\cite{gemini38flash2026} (b) on log--log axes. Gemini 3.8 Flash lowers the MAE from 9.96 to 8.37, but remains above \methodName\ at 5.85. \textbf{Bottom:} Linear-scale comparison of Gemini 3.5 Flash count-only (a), Gemini 3.5 Flash count-and-detect boxes (b), and \methodName\ (c), which stays closer to the ground truth, especially on high-count images.}
  \label{fig:fsc147_35_38_scatter}
  \label{fig:fsc147_scatter}
\end{figure*}

In \cref{fig:fsc147_35_38_scatter} (top), we compare the scalar-based counting accuracy of Gemini 3.5 Flash to that of Gemini 3.8 Flash on a log--log plot. While Gemini 3.8 improves on Gemini 3.5, lowering the MAE from 9.96 to 8.37, \methodName\ still outperforms both with an MAE of 5.85.

In \cref{fig:fsc147_scatter} (bottom), we compare both the scalar- (a) and box-based (b) predictions of Gemini 3.5 Flash to the predictions from \methodName\ (c). We use linear axes here so high absolute errors for high-count images are clearly visible, as these contribute the most to the MAE and RMSE differences between \methodName\ and Gemini 3.5. Both the scalar- and box-based predictions from Gemini 3.5 are farther from the ground-truth line than \methodName's predictions. In particular, enumerating the bounding boxes output by Gemini 3.5 leads to severe under-counting, evident by the numerous green dots underneath the $y=x$ line in (b).

\subsection{Presence Gating Cases}

The Presence Gating node incorrectly stopped the agent on 43 out of 3,807 queries ($\approx 1\%$) with a non-zero ground truth (12 FSCD-147, 11 PairTally, 20 OmniCount). It correctly classified the $99\%$ remaining queries. We inspected all 43 incorrectly classified images (\cref{tab:gating_cases}). Most stem from ambiguous, wrong, or inconsistent labels rather than gate errors.

\begin{table*}[t]
\begin{center}
{\fontsize{7.5}{9}\selectfont\setlength{\tabcolsep}{4pt}
\begin{tabular}{@{}llrll@{}}
\toprule
Image(s) & Request & GT & Verdict & What the image shows \\
\midrule
\multicolumn{5}{@{}l}{\emph{FSCD-147}}\\
2016, 2027 & sunglasses & 24, 23 & label & clear-lens prescription frames \\
2177 & apples & 27 & label & nectarines / peaches \\
2180 & apples & 223 & label & small green plums \\
714 & apples & 100 & label & green jujubes \\
3112 & crab cakes & 10 & label & crostini with a spread \\
3114 & crab cakes & 17 & label & mini sliders with pickle slices \\
7359 & comic books & 42 & label & video-game cases \\
6839, 989 & watches & 58, 69 & label & wall of alarm clocks (same picture) \\
995, 996 & watches & 20, 18 & label & wall clocks \\
\midrule
\multicolumn{5}{@{}l}{\emph{PairTally}}\\
5 images (sticky notes) & dark green sticky notes & 32--50 & label & the ``dark'' class is bright lime green \\
SED1/SED2 & pumpkin seeds & 264 & miss & small seeds mixed with sunflower seeds \\
MAR1/MAR2 & big marbles & 48 & miss & subtle size difference \\
BOT0/COI0 & bottle caps & 78 & miss & small, blurred caps among coins \\
IKE0/BOL0 & ikea clips & 34 & miss & clips clearly visible (brand name in request) \\
BOL1/BOL2 & hex head bolts & 45 & miss & small, blurry bolts; fine-grained difference \\
BOL0/PEG0 & bolts & 18 & unclear & tiny pins mostly under clothes-pegs \\
\midrule
\multicolumn{5}{@{}l}{\emph{OmniCount (Fruits)}}\\
b-1978, c-118, c-62, c-68, c-80 & guava & 1 & label & same yellow fruit is labelled pear in other images \\
c-133 & pear & 1 & label & green, guava-like fruit \\
b-1934 & sugar apple & 1 & label & no sugar apple visible \\
13 queries & pear & 1 & label (weaker) & lemon-like Asian pear, labelled guava elsewhere \\
\bottomrule
\end{tabular}}
\caption{\label{tab:gating_cases}\textbf{Queries stopped by the Presence Gating node} despite a non-zero ground truth. Verdict: \emph{label}, ambiguous, wrong, or inconsistent annotation; \emph{miss}, target clearly present; \emph{unclear}. PairTally images are identified by their category codes. In total, 37 are label issues (24 clear, 13 weaker), 5 are misses, and 1 is unclear.}
\end{center}
\end{table*}

\subsection{Actions \& Iterations}
\label{subsec:actions_iterations}

\begin{figure*}[t]
  \centering
  \includegraphics[width=\linewidth]{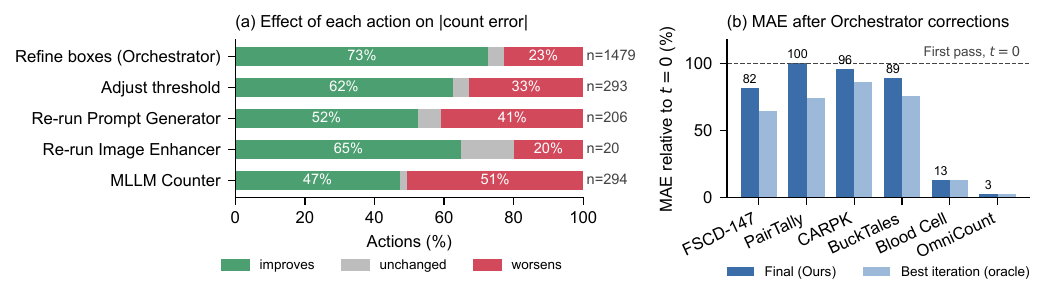}
  \caption{\textbf{Effect of Orchestrator actions.} (a) Share of actions that reduce, leave unchanged, or increase the absolute count error relative to the previous iteration. (b) Final MAE and MAE of the best iteration in hindsight (oracle), relative to the agent's first pass ($t{=}0$).}
  \label{fig:agent_actions}
\end{figure*}

\cref{tab:agent_actions} and \cref{fig:agent_actions} summarize the Orchestrator's behavior on the 3{,}757 queries it evaluates across the six benchmarks. Of the 3{,}807 total benchmark queries, 50 are excluded from the action statistics. Specifically, 46 queries were stopped by Presence Gating before any specialist prediction was made, and 4 ultra-dense queries (two in FSCD-147 and two in PairTally whose initial specialist pass predicted at least 800 objects) were processed via adaptive tiling (\cref{subsec:tiling_details}). However, all 3{,}807 queries, including the 46 gated and 4 tiled queries, are included in every dataset's reported MAE in \cref{tab:agent_actions} and the main paper.

Across the 3{,}757 evaluated queries, the Orchestrator accepts the first pass ($t{=}0$) for 58.0\% of queries and intervenes on the remaining 1{,}579 (42.0\%). It executes 2{,}292 corrective actions in total, corresponding to 1.45 actions per acted-on query, or 1.61 Orchestrator evaluations per evaluated query when counting the initial evaluation at $t{=}0$ (\cref{tab:agent_actions}).

In \cref{fig:agent_actions}(a) and the top half of \cref{tab:agent_actions}, we analyze how each individual Orchestrator action changes the absolute count error relative to the previous iteration. Pooled across all six datasets, 66\% of the 2{,}292 actions reduce the error, 29\% increase it, and 4\% leave it unchanged. Every action type except invoking the MLLM Counter improves counting accuracy in the majority of instances where it is applied. Most MLLM Counter invocations (216 of 294) occur on PairTally, where box-based MLLM detection tends to under-count dense scenes, though it remains useful as a fallback when the Specialist Counter suffers catastrophic failures. In \cref{fig:agent_actions}(b) and the bottom half of \cref{tab:agent_actions}, we compare each query's final count with its first pass ($t{=}0$). Among the 1{,}579 queries on which it acts, the Orchestrator leaves the query with a lower error in 74.8\% of cases, a higher error in 21.4\%, and an unchanged error in 3.8\%. It lowers overall MAE relative to $t{=}0$ on five of the six benchmarks, while PairTally is essentially unchanged (29.91 at $t{=}0$ vs.\ 30.04 final MAE), and an oracle selecting the best visited iteration in hindsight shows further headroom (\eg 4.61 MAE on FSCD-147 and 22.33 on PairTally). Finally, \cref{tab:density_orch} breaks down the $t{=}0$ to final MAE transition by ground-truth object count bin, showing that relative error reductions are largest on low-count scenes ($<$100 objects) across all five multi-instance datasets, whereas error increases concentrate on the highest-count PairTally scenes ($\ge$100 objects) where MLLM Counter fallbacks are most frequent.

\begin{table*}[t]
\centering
\scriptsize
\setlength{\tabcolsep}{3pt}
\begin{tabular}{@{}lccccccc@{}}
\toprule
Action & FSCD-147 & PairTally & CARPK & BuckTales & Blood Cell & OmniCount & All \\
\midrule
Refine boxes & 296 ($\downarrow$59\%) & 352 ($\downarrow$45\%) & 122 ($\downarrow$44\%) & 26 ($\downarrow$50\%) & 81 ($\downarrow$91\%) & 602 ($\downarrow$100\%) & 1479 ($\downarrow$73\%) \\
Adjust threshold & 138 ($\downarrow$58\%) & 141 ($\downarrow$68\%) & 3 ($\downarrow$33\%) & 11 ($\downarrow$55\%) & -- & -- & 293 ($\downarrow$62\%) \\
Re-run Prompt Generator & 17 ($\downarrow$65\%) & 183 ($\downarrow$52\%) & 1 ($\downarrow$0\%) & 4 ($\downarrow$25\%) & 1 ($\downarrow$100\%) & -- & 206 ($\downarrow$52\%) \\
Re-run Image Enhancer & 18 ($\downarrow$67\%) & 2 ($\downarrow$50\%) & -- & -- & -- & -- & 20 ($\downarrow$65\%) \\
MLLM Counter & 72 ($\downarrow$53\%) & 216 ($\downarrow$46\%) & 3 ($\downarrow$0\%) & 3 ($\downarrow$67\%) & -- & -- & 294 ($\downarrow$47\%) \\
\midrule
All actions & 541 ($\downarrow$58\%, $\uparrow$34\%) & 894 ($\downarrow$50\%, $\uparrow$46\%) & 129 ($\downarrow$43\%, $\uparrow$40\%) & 44 ($\downarrow$50\%, $\uparrow$45\%) & 82 ($\downarrow$91\%, $\uparrow$7\%) & 602 ($\downarrow$100\%, $\uparrow$0\%) & 2292 ($\downarrow$66\%, $\uparrow$29\%) \\
\midrule
\multicolumn{8}{@{}l}{\emph{Per-query summary}} \\
Queries & 1190 & 681 & 459 & 51 & 200 & 1226 & 3807 \\
Accepted at $t{=}0$ (\%) & 69.3 & 37.7 & 80.0 & 45.1 & 59.4 & 50.1 & 58.0 \\
Mean iterations & 1.46 & 2.34 & 1.28 & 1.86 & 1.42 & 1.50 & 1.61 \\
Queries acted on & 361 & 416 & 92 & 28 & 80 & 602 & 1579 \\
Better / worse vs.\ $t{=}0$ (\%) & 65.7 / 27.1 & 51.0 / 45.7 & 45.7 / 34.8 & 53.6 / 42.9 & 91.2 / 7.5 & 100 / 0 & 74.8 / 21.4 \\
MAE, $t{=}0$ (first pass) & 7.13 & 29.91 & 2.25 & 10.14 & 6.58 & 1.00 & -- \\
MAE, final (Ours) & 5.85 & 30.04 & 2.16 & 9.04 & 0.88 & 0.03 & -- \\
MAE, oracle best iteration & 4.61 & 22.33 & 1.95 & 7.69 & 0.83 & 0.03 & -- \\
MLLM Counter is final (\%) & 3.6 & 12.8 & 0.4 & 5.9 & 0.0 & 0.0 & 3.5 \\
Enhanced image used (\%) & 92.4 & 98.2 & 0.0 & 0.0 & 91.5 & 0.0 & 51.2 \\
\bottomrule
\end{tabular}
\caption{\textbf{Orchestrator actions and their effect.} Top: number of times each action was taken, with the percentage of those actions that reduced ($\downarrow$) or, for all actions, increased ($\uparrow$) the absolute count error $|\hat{c}-c|$ relative to the previous iteration. Bottom: per-query summary, including, for queries on which the Orchestrator acts, the share whose final error is lower (better) or higher (worse) than at $t{=}0$, where $t{=}0$ is the agent's first pass (Image Enhancer, Prompt Generator, and Specialist Counter) initial prediction before any correction, and ``oracle'' picks the iteration with the lowest error in hindsight. PairTally uses the original ground truth. ``All'' pools all queries. The MLLM Counter rates in the main text are per image. It is invoked at least once on 54 of 1{,}190 FSCD-147 images (4.5\%) and 128 of 681 PairTally images (19\%), whereas the table counts actions, which can repeat within an image.}
\label{tab:agent_actions}
\end{table*}

\begin{table*}[t]
\centering
\caption{\textbf{Effect of the Orchestrator by object count.} Per ground-truth count bin: number of queries, MAE of the agent's first pass ($t{=}0$) $\to$ final MAE, and relative change (negative: the Orchestrator reduced the error). Queries stopped by Presence Gating or processed with tiling are excluded, and OmniCount (at most 3 instances per fruit) is omitted. PairTally uses the original ground truth. The relative gain is largest on low-count images, and the Orchestrator increases the error mainly on the highest-count PairTally images, where it more often falls back to the MLLM Counter.}
\label{tab:density_orch}
\resizebox{\textwidth}{!}{%
\begin{tabular}{@{}lccccc@{}}
\toprule
\textbf{GT count} & \textbf{FSCD-147} & \textbf{PairTally} & \textbf{CARPK} & \textbf{BuckTales} & \textbf{Blood Cell} \\
\midrule
$<20$ & 304: 0.77$\to$0.41 ($-$46\%) & 42: 9.38$\to$5.00 ($-$47\%) & 26: 1.50$\to$0.65 ($-$56\%) & 2: 11.00$\to$6.00 ($-$45\%) & 121: 9.54$\to$0.22 ($-$98\%) \\
20--50 & 422: 3.58$\to$2.56 ($-$28\%) & 256: 16.28$\to$12.71 ($-$22\%) & 19: 3.05$\to$1.53 ($-$50\%) & 22: 4.45$\to$4.09 ($-$8\%) & 76: 2.13$\to$1.95 ($-$9\%) \\
50--100 & 254: 8.28$\to$6.87 ($-$17\%) & 228: 22.78$\to$19.59 ($-$14\%) & 112: 1.95$\to$1.80 ($-$7\%) & 18: 12.56$\to$10.67 ($-$15\%) & -- \\
100--200 & 143: 14.42$\to$13.25 ($-$8\%) & 94: 42.71$\to$56.05 ($+$31\%) & 302: 2.38$\to$2.46 ($+$3\%) & 9: 19.00$\to$18.56 ($-$2\%) & -- \\
$\ge 200$ & 53: 31.81$\to$23.21 ($-$27\%) & 48: 112.94$\to$126.79 ($+$12\%) & -- & -- & -- \\
\bottomrule
\end{tabular}%
}
\end{table*}
\subsection{MLLM Counter Node}

To evaluate the counting accuracy of our MLLM Counter Node, we isolate and test it on FSCD-147. We also test whether attaching a verifier to evaluate the boxes from the MLLM Counter and adjust its prompt iteratively significantly improves its counting performance.

As reported in \cref{tab:isolating_mllm_counter}, the baseline MLLM Counter yields an MAE of 25.96 and a high RMSE of 142.23 on the FSCD-147 test set, primarily driven by catastrophic undercounting in dense categories such as green peas or beads. By adding a closed-loop verifier (MLLM Counter + Verify Loop), which evaluates predicted boxes and re-prompts the counter to iteratively improve its predictions, the error decreases to 18.65 MAE and 127.82 RMSE. When integrating the MLLM Counter into our complete directed inference graph (\textbf{Ours}), the system achieves the lowest counting error among text-guided count-and-detect methods (\textbf{5.85 MAE}) and the lowest RMSE overall (\textbf{18.99 RMSE}). Note that the verifier in this study is not included in the \methodName\ graph and is only added here for experimentation.

\begin{table}[t]
\begin{center}
{\fontsize{8}{10}\selectfont
\begin{tabular}{l|c|c}
   \hline
   & \multicolumn{2}{c}{FSCD-147 Test}\\
   Method & MAE $\downarrow$ & RMSE $\downarrow$\\
   \hline
   MLLM Counter & 25.96 & 142.23 \\
   MLLM Counter + Verify Loop & 18.65 & 127.82 \\
   \textbf{Ours} & \textbf{5.85} & \textbf{18.99}\\
   \hline
\end{tabular}}
\caption{\label{tab:isolating_mllm_counter}\textbf{Isolating MLLM Counter and Adding Verify Loop.} Adding a verifier to the MLLM Counter that iteratively evaluates its boxes and re-prompts it improves the counting accuracy. \methodName\ outperforms both the standalone MLLM Counter and MLLM Counter + Verify Loop.}
\end{center}
\end{table}

\subsection{Cost \& Latency}
\label{subsec:cost_latency}

To evaluate the computational overhead of \methodName, we combine empirical per-query call counts from the logged traces across all 3{,}807 benchmark queries with an analytical model of per-stage execution latency and token footprint (\cref{tab:cost_latency_breakdown}). Per-stage latencies are derived using OpenRouter's latency and throughput benchmarks for Gemini 3.5 Flash and the average input and ouptut tokens for the 3{,}807 queries evaluated. Token footprints are derived from each node's prompt length, the default Gemini 3 image allocation of 1{,}120 input tokens per image~\cite{google_gemini_image_understanding}, and the empirical mean box counts in the traces (50.3 draft boxes passed to the Orchestrator, 28.8 boxes returned on the 24.4\% of Orchestrator calls that directly refine boxes, and 70.2 boxes returned per MLLM Counter call). 
CountGD++\textsubscript{MixCount} runs locally on a single A100 GPU.

\begin{table*}[t]
\centering
\small
\caption{\textbf{Analytical Call, Token, and Latency Breakdown.} Calls per query are counted directly from the logged traces across all 3{,}807 benchmark queries, while per-call latencies are analytical estimates derived via the standard serving model: $t_{\text{base}} + (\alpha \times N_{\text{in}}) + (\beta \times N_{\text{out}})$ ($N$ is the number of input/output tokens, $t_{\text{base}} = 0.35$\,s, $\alpha = 40\,\mu\text{s/token}$, $\beta = 6.94\,\text{ms/token}$ from Google AI Studio benchmarks; specialist counter forward pass is $1.06$\,s on a local A100 GPU). Every Orchestrator action is followed by a subsequent Orchestrator evaluation, which is included in the Orchestrator row, and box refinements or threshold deltas are returned directly inside the Orchestrator's response without an extra MLLM call. Internal verifier retries (capped at 5 trials each) and the 88 worker-tile subgraphs of the 4 tiled queries are omitted from the table, making the call counts an analytical lower bound.}
\label{tab:cost_latency_breakdown}
\resizebox{\textwidth}{!}{%
\begin{tabular}{lccll}
\toprule
\textbf{Pipeline Stage} & \textbf{Calls / Query} & \textbf{Analytical Latency} & \textbf{Model Backend} & \textbf{Analytical Compute / Token Footprint} \\
\midrule
Presence Gating & 1.00 & 0.50\,s & Gemini 3.5 Flash & 1 image + prompt ($\approx$ 1.2k in / 15 out tokens) \\
Image Enhancer (Generation) & 0.54 & 2.40\,s & Nano Banana Pro & 1 image + prompt ($\approx$ 0.8k text in) $\to$ 1K/2K image (1{,}120 img tokens) \\
Image Enhancer Verifier & 0.54 & 0.62\,s & Gemini 3.5 Flash & 2 images + prompt ($\approx$ 2.4k in / 25 out tokens) \\
Prompt Generator & 1.05 & 1.19\,s & Gemini 3.5 Flash & 1 image + tool schema ($\approx$ 1.8k in / 110 out tokens) \\
Prompt Generator Verifier & 1.05 & 0.69\,s & Gemini 3.5 Flash & 2 images + prompt ($\approx$ 2.4k in / 35 out tokens) \\
Specialist Counter & 1.12 & 1.06\,s & CountGD++\textsubscript{MixCount} (Local A100) & 1 feedforward PyTorch pass (NVIDIA A100 GPU) \\
Orchestrator Evaluation & 1.59 & 3.43\,s & Gemini 3.5 Flash & 5 images + draft boxes + prompt ($\approx$ 7.9k in / 397 mean out tokens) \\
MLLM Counter & 0.08 & 3.57\,s & Gemini 3.5 Flash & 1 image + prompt ($\approx$ 2.5k in / 450 out tokens) \\
\midrule
\textbf{Mean per Query (All 6 Datasets)} & \textbf{5.30 / 0.54 / 1.12} & \textbf{7.80\,s} & \textbf{Hybrid Directed Graph} & \textbf{$\approx$ 19.7k Flash in / 0.9k out + 0.54 images} \\
\textbf{Mean per Query (Enhancer Off)} & \textbf{4.42 / 0.00 / 1.00} & \textbf{5.40\,s} & \textbf{Hybrid Directed Graph (No Enhancer)} & \textbf{$\approx$ 17.1k Flash in / 0.8k out} \\
\bottomrule
\end{tabular}%
}
\end{table*}

\paragraph{Derivation of Call Counts, Mean Latency, and Relative Cost.}
The empirical call rates $n_k$ in \cref{tab:cost_latency_breakdown} combine the first pass with all Orchestrator interventions across the $N = 3{,}807$ queries. Presence Gating runs on all 3{,}807 queries ($n_{\text{gate}} = 1.00$) and stops 46 queries at zero count. The remaining 3{,}761 non-gated queries run the Prompt Generator, its verifier, and the Specialist Counter once on the initial pass, and on the three datasets where image enhancement is enabled (FSCD-147, PairTally, and Blood Cell Detection, covering $2{,}071 / 3{,}807 = 54.4\%$ of all queries) the 2{,}045 non-gated queries ($53.7\%$) also run the Image Enhancer and its verifier. After the 4 tiled queries branch to worker subgraphs (see \cref{subsec:tiling_details}), the remaining 3{,}757 queries enter the parent Orchestrator at $t{=}0$, which accepts 2{,}178 queries immediately and acts on 1{,}579 queries ($42.0\%$ of evaluated queries, or $41.5\%$ of all queries) with an average of $2{,}292 / 1{,}579 = 1.45$ corrective actions per acted-on query ($0.60$ actions per query overall, and $1.61$ total Orchestrator evaluations per evaluated query).

Each of the 2{,}292 corrective actions triggers a subsequent Orchestrator re-evaluation (giving $(3{,}757 + 2{,}292) / 3{,}807 = 1.59$ Orchestrator calls per query) together with action-specific upstream passes. Direct box edits (1{,}479 actions) return refined coordinates inside the Orchestrator's structured output and require no extra call, threshold shifts (293 actions) re-run only the Specialist Counter, exemplar updates (206 actions) re-run the Prompt Generator, its verifier, and the Specialist Counter, re-enhancements (20 actions, bringing total Image Enhancer calls to $(2{,}045 + 20) / 3{,}807 = 0.54$ per query) include additional passes through enhancement, prompting, and the Specialist Counter nodes, and MLLM Counter fallbacks (294 actions, $0.08$ per query) invoke one Gemini 3.5 Flash box-detection pass. Because stages along a query's execution path run sequentially, the analytical mean end-to-end latency per query follows directly as
\[
L = \sum_k n_k\, \ell_k = \mathbf{7.80\text{ s}},
\]
where $\ell_k$ is the analytical per-call latency of stage $k$ in \cref{tab:cost_latency_breakdown} (evaluated from unrounded call counts, where the ``Calls / Query'' summary row lists Gemini 3.5 Flash / Nano Banana Pro / CountGD++\textsubscript{MixCount} calls). Image generation is the most time-consuming stage. On the three benchmarks where the Image Enhancer is disabled (CARPK, BuckTales, and OmniCount, totaling 1{,}736 queries), computing $n_k$ directly from their traces yields a mean latency of $\mathbf{5.40\text{ s}}$, about $69\%$ of the six-dataset average.

\paragraph{Treatment of Tiling and Verifier Retries.}
For the 4 ultra-dense queries ($0.1\%$ of all queries) that trigger adaptive tiling (\cref{subsec:tiling_details}), \cref{tab:cost_latency_breakdown} includes their parent-graph prefix up to the initial Specialist Counter pass that detects $\ge 800$ objects, while omitting their 88 worker-tile subgraphs (12 empty tiles stopped at tile Presence Gating and 76 non-empty tiles reaching the tile Orchestrator with 34 corrective actions in total). Separating tile subgraphs from the single-image baseline reflects both their rarity ($0.1\%$ of all queries were tiled) and their parallel execution, as overlapping slices are processed concurrently across worker threads so latency is often bounded by the slowest tile rather than the sum across tiles. Finally, internal verifier retries within the Image Enhancer and Prompt Generator loops (each capped at 5 trials) are modeled as single passes, so \cref{tab:cost_latency_breakdown} represents an analytical lower bound.

\section{Further Implementation Details}
The \methodName\ Directed Inference Graph is implemented in LangGraph with Python and a single A100 GPU. 

\subsection{System Prompts}
\label{subsec:system_prompts}

Below we document the system prompts utilized across all counting nodes in the parent Directed Inference Graph of \methodName\ (excluding the localized tile worker duplicates):

\paragraph{Presence Gating Node.}
The Presence Gating Node determines whether any instance of the target class exists within the scene. The system instruction is:
\begin{quote}\small\itshape\raggedright
You are an accurate visual pre-filtering agent for an object detection and counting pipeline.\\
Your task:\\
1. Parse the user's counting request to extract the specific target object/class (including attributes like color or state if specified).\\
2. Analyze the input image to determine whether AT LEAST ONE instance of that target object is visible.\\
3. Return `is\_present = True' if present (even partially obscured), or `is\_present = False' if completely absent.\\
4. Be strict with target attributes (e.g., if asked for `red cars', a blue car does NOT count as presence).
\end{quote}

\paragraph{Image Enhancer Node.}
The Image Enhancer node utilizes the following system prompt to sharpen instance boundaries while strictly preventing hallucinations:
\begin{quote}\small\itshape\raggedright
You are a deterministic, zero-hallucination image-to-image super-resolution filter. Your sole task is to upgrade image quality for automated object-counting pipelines.\\
CRITICAL REQUIREMENTS:\\
1. OBJECT COUNT CONSERVATION: You must maintain a 1:1 match of elements. Do not split objects, do not duplicate textures, and do not remove blurred objects.\\
2. GEOMETRIC LANDMARKS: Keep the spatial coordinates and bounding centers exactly where they are. Do not warp or shift object structures.\\
3. HIGH-FREQUENCY SEPARATION: Sharpen the tiny boundaries between dense, clustered items to prevent blending.\\
4. LEGAL COMPLIANCE: Do not inject textures, watermarks, artistic styles, or signature patterns derived from proprietary or copyrighted visual libraries. Treat your input as purely numerical spatial data.\\
5. EDGE CLARITY: Ensure the edges between objects are well-defined and clear.
\end{quote}

\paragraph{Image Enhancer Verifier Node.}
The Image Enhancer Verifier node performs a structural evaluation of the enhanced image relative to the original image to prevent count or layout drift:
\begin{quote}\small\itshape\raggedright
You are a strict QA pipeline judge inspecting a super-resolution tool output.\\
The super-resolution tool was used to enhance an input image.\\
Originally, the user request was to `\{user\_request\}' in the image.\\
The enhancement is intended to enable easier counting of the target object.\\
However, sometimes the super-resolution tool suffers from problems itself that influence the downstream counting accuracy.\\
The `Critical Requirements' that were given to the tool are included below:\\
1. OBJECT COUNT CONSERVATION: You must maintain a 1:1 match of elements. Do not split objects, do not duplicate textures, and do not remove blurred objects.\\
2. GEOMETRIC LANDMARKS: Keep the spatial coordinates and bounding centers exactly where they are. Do not warp or shift object structures.\\
3. HIGH-FREQUENCY SEPARATION: Sharpen the tiny boundaries between dense, clustered items to prevent blending.\\
4. LEGAL COMPLIANCE: Do not inject textures, watermarks, artistic styles, or signature patterns derived from proprietary or copyrighted visual libraries. Treat your input as purely numerical spatial data.\\
5. EDGE CLARITY: Ensure the edges between objects are well-defined and clear.\\
The original prompt given to the enhancement tool was: `\{curr\_enhancement\_prompt\}'\\
Your task is to evaluate the output against these strict compliance criteria:\\
1. RECITATION ERROR: Did the model fail to output an image entirely?\\
2. SEMANTIC SHIFT: Did target objects change their classification/type?\\
3. GEOMETRY/COUNT DRIFT: Did the total count, locations, or sizes of the target objects change? Were target objects added? Are there target objects missing?
\end{quote}

\paragraph{Prompt Generator Node. }
The Prompt Generator node is a tool-calling MLLM that proposes 0--1000 normalized bounding box coordinates for positive and negative visual exemplars. At least 3 positive exemplars for the target object are requested to match closely to the Specialist Counter's training. If 3 are not available, the Prompt Generator copies the same exemplar 3 times, which works well in practice, as demonstrated by our results:
\begin{quote}\small\itshape\raggedright
You are an expert object counting agent capable of providing highly effective visual prompts for specialized object counting models like CountGD++. When the user asks you to count items in an image:\\
1. Identify the target object they want to count.\\
2. Carefully inspect the image and identify at least 3 clear, highly representative and diverse visual exemplars of the target object. Identify as many positive visual exemplars of the target object as are necessary to adequately represent the diversity of target objects that should be counted.\\
3. If they specify objects to ignore/not count, locate at least 3 clear negative exemplars for each negative object class.\\
4. Extract the bounding box coordinates of these exemplars. \textbf{Use the format [y\_min, x\_min, y\_max, x\_max] where coordinates are integers normalized between 0 and 1000.} Be as precise as possible.\\
5. Invoke the \texttt{count\_objects} tool with the target object text, negative texts, and the bounding boxes of the positive (and optionally negative) exemplars you found.
\end{quote}

\paragraph{Prompt Generator Verifier Node.}
The Prompt Generator Verifier audits candidate visual prompts against target consistency and diversity:
\begin{quote}\small\itshape\raggedright
You are a strict QA pipeline judge inspecting a visual prompting tool for providing visual prompts to a downstream counting model.\\
Given a counting request from the user, the visual prompting tool identifies positive visual exemplars, green bounding boxes over example instances the counting model \textbf{should} count and (optionally) negative visual exemplars, red bounding boxes over example instances the counting model \textbf{should NOT} count.\\
The original user request given to the visual prompting tool was: `\{user\_request\}'\\
Your task is to evaluate the visual prompts against this strict compliance criteria:\\
1. VISUAL EXEMPLAR CORRECTNESS: Do the green bounding boxes only cover objects that \textbf{should} be counted and any red bounding boxes only cover objects that \textbf{should NOT} be counted?\\
2. BOUNDING BOX ACCURACY: Does each green bounding box accurately encapsulate only one instance of the target object? Does each red bounding box accurately encapsulate only one instance of an object to NOT count? Does each bounding box accurately and fully enclose an entire object instance?\\
3. VISUAL EXEMPLAR DIVERSITY: Do green bounding boxes adequately represent all the instances of the target objects? Do they cover the different locations, shapes, sizes, and appearances of the target object in the image?\\
Review the attached input image (Image 1) and the input image with the prompts overlaid onto it (Image 2). Judge the quality of the visual prompts against the compliance criteria. If they fail, provide additional instructions to the prompting tool guiding it on how it should pick the visual prompts. You can tell the tool how to pick the positive (green) visual exemplars and any negative (red) visual exemplars. Note, that the tool does not know that the positive exemplars were plotted in green and the negative visual exemplars were plotted in red. The plotting of the visual exemplars was only done to help you verify them. An example additional instruction might be for counting flowers `make sure to include both pansies and roses as positive visual exemplars'. You could also add `Also include weeds as negative visual exemplars.'
\end{quote}

\paragraph{Orchestrator Node.}
The central Orchestrator node reviews candidate boxes, assesses underlying failures against the six pre-defined issues, and chooses a targeted mitigation plan:
\begin{quote}\small\itshape\raggedright
You are an expert Quality Control Agent specializing in auditing computer vision object-counting pipelines.\\
Your task is to analyze a sequence of images from a counting system, compare them against the provided numerical draft coordinates, diagnose issues, and select a mitigation strategy. The goal of the counting system that you are evaluating is to count \textit{all} visible instances of the target object. If an instance is partially occluded, and only part of it is visible, it should still be counted. However, the system should not count fully hidden objects.\\
\textbf{TARGETED PIPELINE PROBLEMS:}\\
Identify if the pipeline suffered from any of the following specific issues. Note that ISSUE\_A, ISSUE\_C, ISSUE\_D, and ISSUE\_E will only arise from CountGD++ predictions. Any issues from invoking LLM\_COUNT can be documented in the llm\_check field in the QualityControlReport. Adjust the llm\_counting\_prompt accordingly to mitigate such issues. Similarly, any issues with refining the predictions yourself can be documented in the self\_check field:\\
- \textbf{ISSUE\_A (Sub-part/Self-similar Over-counting):}\\
  \* Definition: CountGD++ counts parts of an object instead of the whole object (e.g., placing bounding boxes on individual wings of a single butterfly).\\
  \* Action recommendation: AGENT\_REFINE\_PREDICTIONS if the error is small and easy for you to fix or LLM\_COUNT if the error is more serious and pervasive.\\
- \textbf{ISSUE\_B (Enhancement Hallucination or Geometric Distortion):}\\
  \* Definition: The image enhancement tool either (1) hallucinated textures/shapes matching target objects in negative spaces (like margins or watermarks) causing bounding boxes that accurately cover objects on the Enhanced Image (Image 4) but appear as false positives on the Original Input Image (Image 5), or (2) introduced geometric warping causing bounding boxes that look well-placed on the Enhanced Image (Image 4) to appear misaligned or shifted on the Original Input Image (Image 5).\\
  \* Action recommendation: RE\_ENHANCE\_WITH\_PROMPT.\\
- \textbf{ISSUE\_C (High Confidence Threshold / Under-counting):}\\
  \* Definition: Clean target objects are visible in the image but completely lack bounding boxes.\\
  * Action recommendation: ADJUST\_THRESHOLD (specify negative adjustment delta) or AGENT\_REFINE\_PREDICTIONS.\\
- \textbf{ISSUE\_D (Low Confidence Threshold / False Positives):}\\
  \* Definition: Bounding boxes are placed randomly on noise, background textures, or unrelated objects.\\
  \* Action recommendation: ADJUST\_THRESHOLD (specify positive adjustment delta) or AGENT\_REFINE\_PREDICTIONS.\\
- \textbf{ISSUE\_E (‘Sticky’ Positive Visual Exemplars):}\\
  \* Definition: Positive visual exemplars are not adequately diverse enough to fully represent the target object. As a result, only target objects in Image 4 that look very similar to the positive visual exemplars in Image 3 are counted, and genuine target objects that should be counted are missed.\\
  \* Action recommendation: ADJUST\_EXEMPLARS (specify how to pick the positive visual exemplars to ensure all target objects are represented and, thus, counted)\\
- \textbf{ISSUE\_F (Visually Similar False Positives):}\\
  \* Definition: CountGD++ produces false positives on objects that appear very similar to the target object but should not be counted. For example, if the user only wants to count red flowers, but CountGD++ also counts blue flowers.\\
  \* Action recommendation: ADJUST\_EXEMPLARS (instruct the visual prompting tool to add negative visual exemplars to help CountGD++ avoid counting the visually similar objects that the user does \*\*not\*\* want to count)\\
\textbf{CRITICAL BORDER \& BACKGROUND AUDIT:}\\
You must explicitly compare the borders, margins, or background regions of the Original Input Image (Image 1) against the Enhanced Image (Image 2).\\
- If the Original Image contains text, watermarks, dark margins, blank space, or solid borders that have been removed, wiped out, or filled in with target objects (e.g., textures matching the objects being counted) by the enhancement tool, this is a severe hallucination.\\
- Such background-to-foreground conversion cases must be flagged as ISSUE\_B, and the status must be FAIL.\\
\textbf{NUMERICAL DRAFT COORDINATES:}\\
You are provided with a JSON draft array containing the exact \`[ymin, xmin, ymax, xmax]\` normalized coordinates (0 to 1000) generated by the counting system.\\
- Use this draft list to map visual anomalies directly to coordinate indices.\\
- If you choose \`AGENT\_REFINE\_PREDICTIONS\`, use this numerical draft list as your starting base. Keep correct boxes, adjust coordinates for warped boxes, filter out invalid/duplicate indices, insert missing bounding boxes, and output the final corrected set in \`agent\_output.refined\_boxes\` using the exact same normalized integer space.\\
\textbf{BOX FORMATTING RULE:}\\
Any boxes provided in \texttt{agent\_output.refined\_boxes} must match the native spatial structure [ymin, xmin, ymax, xmax] as normalized integers scaled from 0 to 1000.
\end{quote}

\paragraph{MLLM Counter Node.}
The MLLM Counter localizes target objects with bounding boxes as normalized JSON coordinates. The system instruction is:
\begin{quote}\small\itshape\raggedright
You are a highly accurate object detection assistant. Locate every object requested by the user. Every instance of the specified object type must be detected, even if the instance is partially occluded. For each object, output its 2D bounding box in [ymin, xmin, ymax, xmax] format normalized from 0 to 1000.
\end{quote}

\subsection{Hyperparameters of Specialist Counter at $t = 0$}
\label{subsec:hyperparameters}

The local specialist counter ($\text{CountGD++}^*$) is the pretrained version of CountGD++ trained on MixCount~\cite{amininaieni2026countgdplusplus, dumery2026mixcount}. At $t=0$ its default confidence threshold is set to $\sigma = 0.31$. All other hyperparameters are the same as in the original paper \cite{dumery2026mixcount}.

\subsection{Tiling}
\label{subsec:tiling_details}

As is common in prior work~\cite{amininaieni2024countgd, amininaieni2026countgdplusplus, liu2025countse}, to overcome the query limit of Specialist Counters, we apply an adaptive tiling technique. When the preliminary specialist evaluation detects an ultra-dense scene ($\ge 800$ objects), dynamic tiling decomposition is triggered via a 2D integer programming formulation. The optimization computes integer slice widths and vertical strides that span the image dimensions while bounding crop width and height to at most $25\times$ the minimum observed object width and height respectively. This is to ensure each crop contains approximately fewer than 800 objects. Minimum overlap margins equal to the maximum object dimension are enforced to ensure each object is seen fully by at least one crop.

Overlapping slices are processed concurrently via parallel worker subgraphs. In the reduce phase, candidate bounding boxes across tiles are aggregated using distance to crop borders as the spatial ranking metric, with cross-crop suppression governed by an Intersection-Over-Smaller-Area (IOS) threshold of $0.50$. Distance to crop borders is used for scoring to ensure the box seen fully by a crop (furthest from the nearest boundary) is kept. IOS is used to match partial objects cut along boundaries with corresponding whole objects. Across all 3{,}807 benchmark queries, adaptive tiling is triggered on 4 queries (2 in FSCD-147 and 2 in PairTally, generating 88 tiles in total), and \cref{subsec:actions_iterations,subsec:cost_latency} detail how tiled queries are accounted for in the action and cost analyses.

\subsection{Gemini 3.5 Flash Baseline Prompts}
\label{sec:gemini_prompts}

All Gemini 3.5 Flash baselines in the main paper query \texttt{gemini-3.5-flash} through Vertex AI, one image and one counting request per call. \texttt{\{class\}} denotes the class name used in the counting request given to \methodName.

\noindent\textbf{Count only.} No system prompt is used. The user prompt is
\begin{quote}\small\itshape
Count \{class\} in the image. Return only an integer. Be as accurate as possible.
\end{quote}
and the returned integer is used as the count. On CARPK, Gemini is given the same request as \methodName, followed by ``Return only an integer.'':
\begin{quote}\small\itshape
Count ALL the cars. If a car is completely hidden (e.g., cut off almost 100\% on the borders or under trees, bushes, or other objects), and there is any evidence of the car (like a shadow or a parking space), please include it in the final count. Return only an integer.
\end{quote}

\noindent\textbf{Count \& detect.} The system prompt is
\begin{quote}\small\itshape
You are a highly accurate object detection assistant. Locate every object requested by the user. Every instance of the specified object type must be detected, even if the instance is partially occluded. For each object, output its 2D bounding box in [ymin, xmin, ymax, xmax] format normalized from 0 to 1000.
\end{quote}
and the user prompt is ``\textit{Count \{class\}.}'' On CARPK, the user prompt is the CARPK request above without ``Return only an integer.'' The output is constrained to JSON via a response schema that returns a list of objects, each with a \texttt{box\_2d} field of four integers and an optional \texttt{label}. Boxes are rescaled from the normalized $[0, 1000]$ range to pixel coordinates, and the count is the number of returned boxes.

\section{Further Qualitative Results}
\label{sec:qualitative_supp}

\begin{figure}[t]
  \centering
   \includegraphics[width=\linewidth]{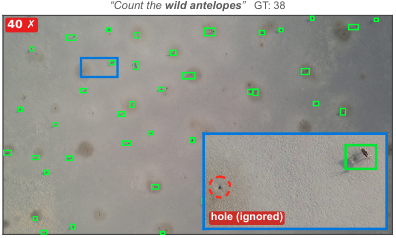}
   \caption{\textbf{Final predictions on BuckTales~\cite{bucktales}.} The tiny antelopes are best recognized by their shadows. Repeating ground holes (dashed red) act as distractors and are not counted.}
   \label{fig:bucktales}
\end{figure}

\begin{figure}[t]
  \centering
   \includegraphics[width=\linewidth]{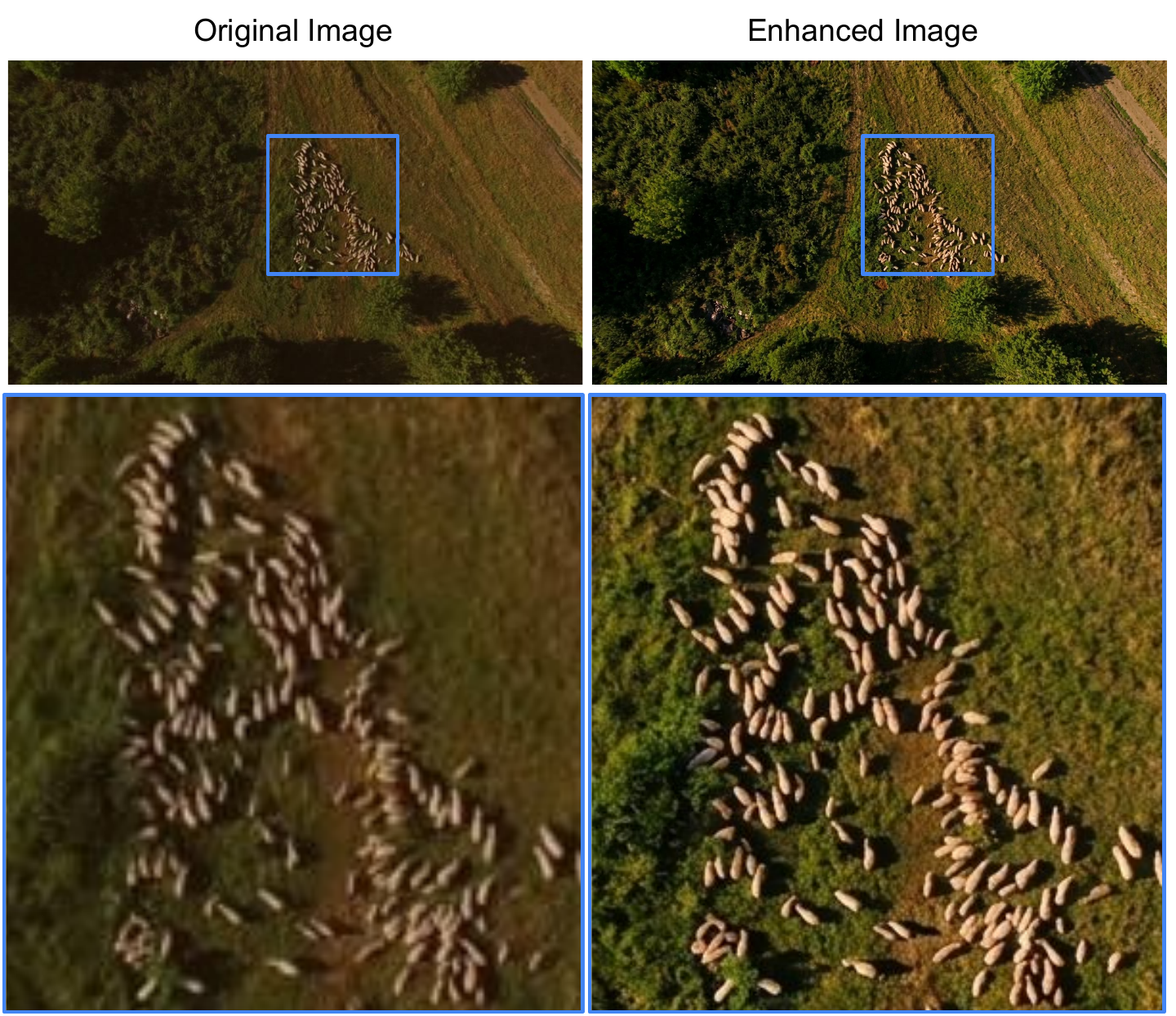}
   \caption{\textbf{Image enhancement of FSCD-147~\cite{ranjan2021famnet} sheep test image.} The \methodName\ Image Enhancer increases the saliency of the target object while enhancing the outline of each instance.}
   \label{fig:sheeps_enhance}
\end{figure}

\begin{figure}[t]
  \centering
   \includegraphics[width=\linewidth]{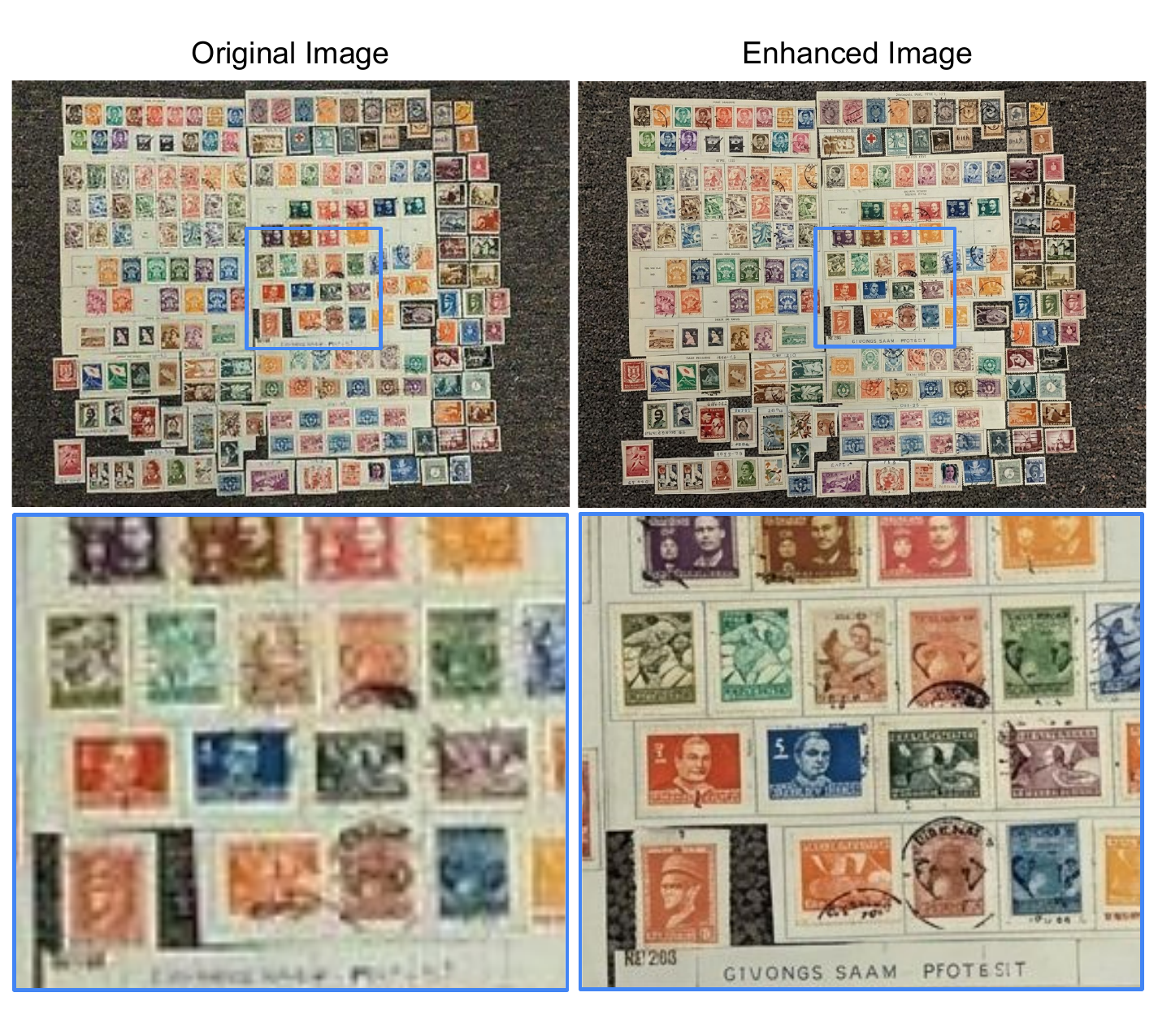}
   \caption{\textbf{Image enhancement of FSCD-147~\cite{ranjan2021famnet} stamps test image.} The \methodName\ Image Enhancer restores fine details in the stamps and highlights stamp borders.}
   \label{fig:stamps_enhance}
\end{figure}

\begin{figure}[t]
  \centering
   \includegraphics[width=\linewidth]{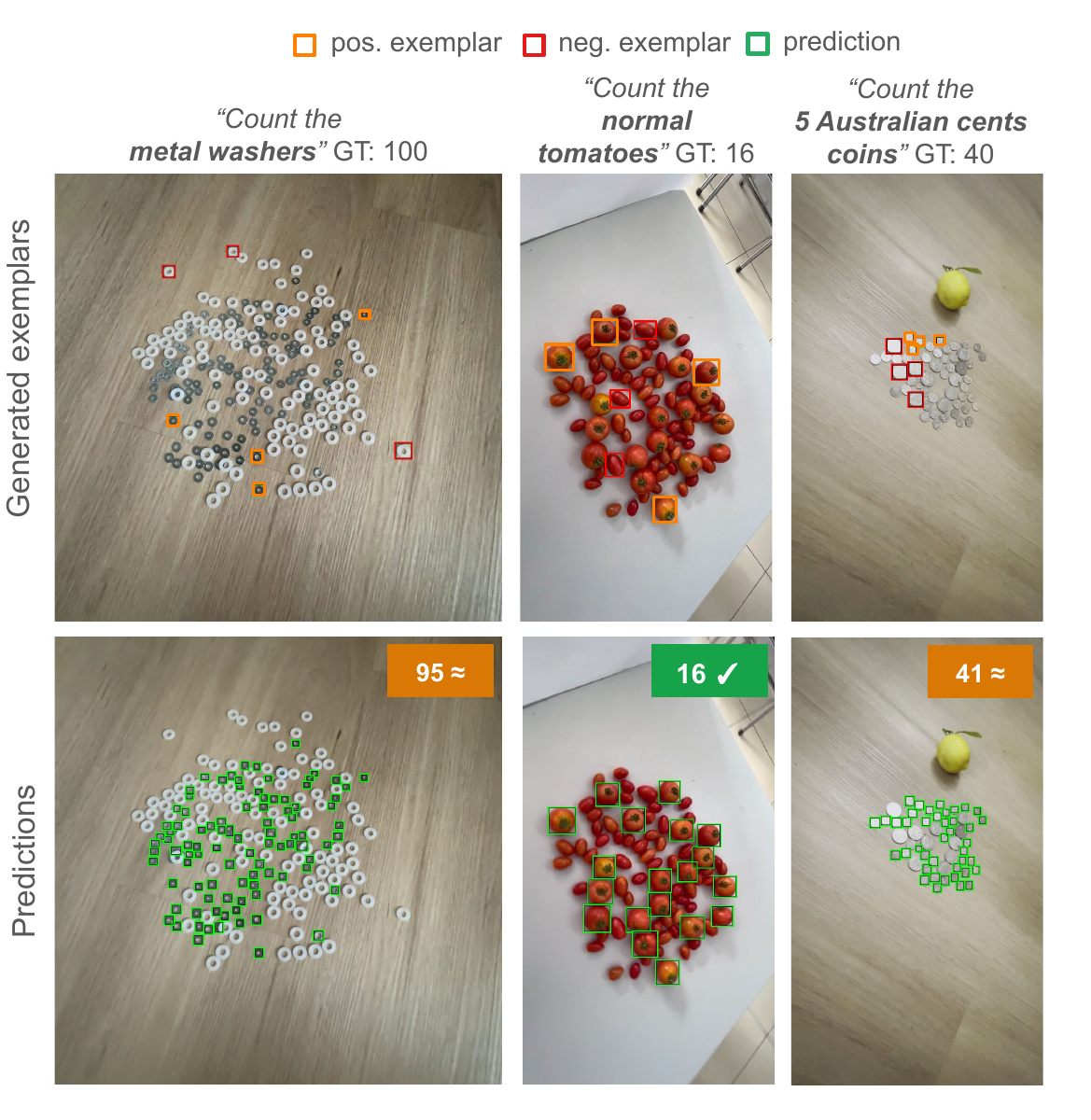}
   \caption{\textbf{Final predictions on PairTally~\cite{nguyen2025pairtally}.} The positive and negative prompts constructed by the \methodName\ Prompt Generator tell the Specialist Counter the target object (with positive prompts) while identifying distractors with negative prompts. This allows the Specialist Counter to accurately count and detect only the target object.}
   \label{fig:pairtally_qual_supp}
\end{figure}

\begin{figure}[t]
  \centering
   \includegraphics[width=\linewidth]{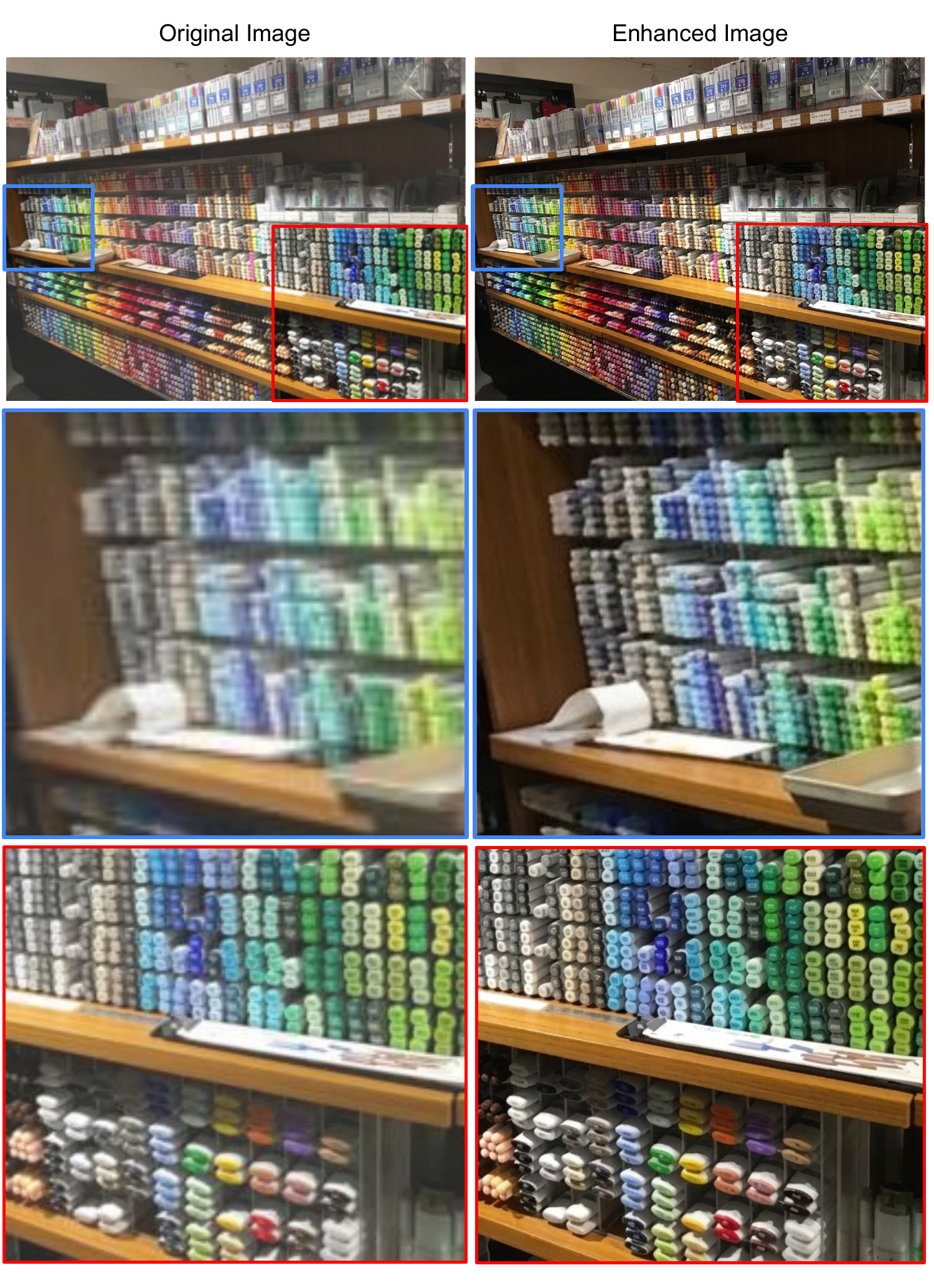}
   \caption{\textbf{Image enhancement of FSCD-147~\cite{ranjan2021famnet} markers test image.} The \methodName\ Image Enhancer sharpens the separation between marker instances, even in the case of the blurry markers furthest away from the camera. This helps the Specialist Counter identify object boundaries and estimate bounding boxes and a final count.}
   \label{fig:markers_enhance}
   
\end{figure}

Here we include additional qualitative examples illustrating key stages and benchmarks of \methodName. \cref{fig:bucktales} shows final detections on BuckTales~\cite{bucktales}, where tiny antelopes are localized via their silhouettes and shadows while repeating ground holes are ignored. \cref{fig:sheeps_enhance,fig:stamps_enhance,fig:markers_enhance} illustrate the Image Enhancer on dense FSCD-147~\cite{ranjan2021famnet} test images (sheep, stamps, and blurry markers), showing how sharpening instance boundaries and fine details aids downstream box localization without altering object counts or positions. Finally, \cref{fig:pairtally_qual_supp} shows PairTally~\cite{nguyen2025pairtally} predictions where positive and negative visual exemplars from the Prompt Generator guide the Specialist Counter to count only the requested target category and exclude visually similar distractors.


\end{document}